\documentclass{article} % For LaTeX2e
\usepackage{iclr2027_conference,times} % Default format of ICLR 2027

\usepackage[all]{stylekit}

\newcommand{\method}{PARE}

\title{
Structural Neglect Matters: Overfitting and Its Mitigation in Graph Contrastive Learning
}

\author{
Chengpei Wu$^{1}$, Lilin Zhang$^{2}$ \& Yang Lou$^{1}$\thanks{Corresponding author: \texttt{ylou@hiroshima-u.ac.jp}.}\\
$^{1}$Graduate School of Advanced Science and Engineering, Hiroshima University\\
$^{2}$College of Computer Science, Sichuan University\\
\texttt{\{chengpei-wu,ylou\}@hiroshima-u.ac.jp, zhanglilin@stu.scu.edu.cn}
}

\iclrfinalcopy

\begin{document}
\maketitle
\initappendixtoc

\begin{abstract}
	Graph contrastive learning (GCL) has emerged as an effective framework for unsupervised graph representation learning, typically relying on GNN-based encoders to capture informative representations from both node attributes and graph structure. Despite the common expectation that optimizing contrastive objectives improves the discriminability of representations for downstream tasks, we reveal that excessive optimization of the graph contrastive objective can instead degrade the learned representations. Specifically, as optimization proceeds, the encoder progressively loses structural information, ultimately reducing the discriminability of the resulting representations for downstream tasks. We refer to this phenomenon as \emph{contrastive overfitting}. Through theoretical analysis and extensive empirical investigation, we further identify the mechanism underlying contrastive overfitting and characterize how excessive contrastive optimization leads to the progressive degradation of structural information. Guided by these findings, we propose Progress--Adaptive REgulation ({\method}), a simple yet effective adaptive training strategy that can be integrated into existing GCL methods to mitigate contrastive overfitting. Extensive experiments demonstrate the effectiveness of {\method} across various GCL methods.
\end{abstract}

\section{Introduction}\label{sec:intro}
% graph contrastive learning in general

Contrastive learning has emerged as a promising paradigm for unsupervised representation learning, as it learns representations without relying on annotated labels \citep{oord2018representation, chen2020simple, Tschannen2020On}. Graph contrastive learning (GCL) extends this paradigm to graph-structured data and has become a powerful approach for unsupervised graph representation learning \citep{liu2022graph, ju2024towards}. GCL typically trains a graph encoder, such as a graph convolutional network (GCN) \citep{kipf2017semisupervised}, to learn informative and discriminative node embeddings for downstream tasks such as node classification.
	{Among existing GCLs, the InfoNCE-based contrastive framework \citep{oord2018representation,zhu2020deep} has emerged as the dominant training framework.\fulljustify}

\begin{wrapfigure}{r}{0.35\textwidth}
	\vspace{-5mm}
	\centering
	\includegraphics[width=\linewidth]{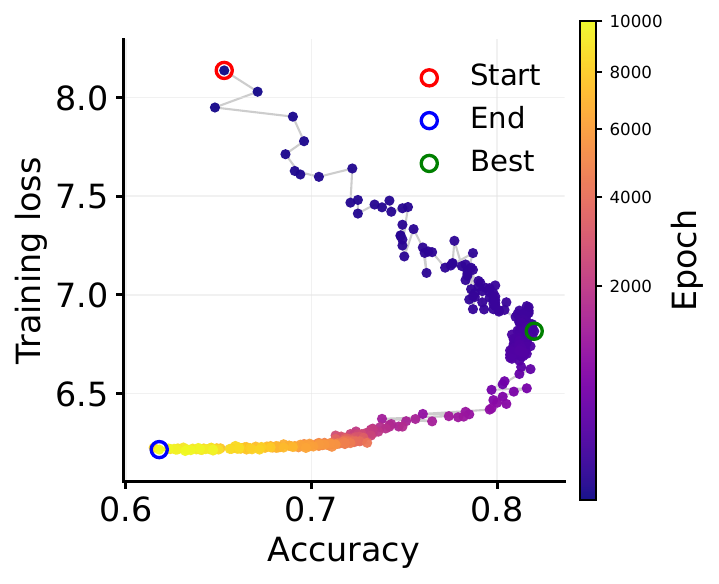}
	\caption{Contrastive overfitting of GRACE \citep{zhu2020deep} on the Cora dataset \citep{yang2016revisiting}.}
	\label{fig:overfitting}
	\vspace{-5mm}
\end{wrapfigure}

Although previous studies have reported favorable performance gains from InfoNCE-based GCL methods \citep{zhu2020deep, zhu2021an, zhu2021Graph, xia2022progcl}, closer inspection reveals a potential misalignment between the contrastive optimization and downstream performance. Ideally, better optimization of the GCL objective is expected to yield representations with improved downstream performance. However, empirical evidence suggests that this correspondence is inconsistent: convergence of the contrastive objective does not necessarily yield better representations and may even degrade downstream performance. We refer to this form of misalignment as \emph{contrastive overfitting}.

As shown in \cref{fig:overfitting}, while the graph contrastive loss decreases almost monotonically toward convergence, downstream performance exhibits a clear rise-then-fall trajectory despite the continued decrease in contrastive loss. This pattern is consistently observed across different datasets and models, as detailed in \cref{sec:optimization_dynamics,sec:exp}. It is worth noting that this issue is problematic in a strictly unsupervised setting, where downstream labels are unavailable for model selection and therefore cannot be used for early stopping or hyperparameter tuning. Consequently, the number of training iterations is often selected through extensive trial-and-error experiments. Such evaluations can obscure the gap between graph contrastive optimization and downstream representation quality.

This anomalous behavior raises two fundamental questions: \emph{What causes contrastive overfitting, and how can it be effectively mitigated?}
In this paper, we attribute contrastive overfitting to the topology-agnostic nature of the instance-discrimination objective in GCL. Generally, although graph encoders encode structural information into node embeddings, the contrastive objective treats nodes as independent instances and does not explicitly preserve their structural dependencies. Excessive optimization may therefore favor instance-level separability over structural preservation, causing the encoder to gradually discard encoded structural information.
Prior studies have addressed related issues, including hard-negative mining \citep{xia2022progcl,hao2024towards}, positive set expansion\citep{li2023homogcl}, negative sampling \citep{chi2024enhancing,huang2025does}, optimization conflict \citep{he2024new, ji2024regcl,lin2025caligcl}, over-alignment \citep{liu2024perfect,shan2026revisiting}, and downstream discrepancy \citep{kaili2023calibrating}, which align to some extent with our claim.
Nevertheless, their improvements remain susceptible to over-optimization and thus fail to directly address the overfitting issue considered in this work. We further discuss closely related work in \cref{sec:contrastive_overfitting_related}.

Motivated by the insight that instance-discrimination objectives in GCL do not explicitly preserve graph topology, we provide both theoretical and empirical evidence that the InfoNCE-based GCL objective can drive a graph encoder toward a topology-insensitive embedding subspace. In \cref{sec:theory}, we first characterize the topology-independent geometry induced by the InfoNCE-based objective, showing that its optimum is determined by positive-pair alignment and instance-wise separation without requiring graph structural information. We then establish that such structural degeneration can directly impair downstream performance when the target downstream task strongly depends on graph structural information. Beyond these theoretical results, we empirically investigate the optimization dynamics of GCL objective and reveal a consistent transition from an early high-marginal-return regime, where representation updates efficiently reduce the contrastive objective while preserving useful structure, to a late low-marginal-return regime, where continued representation drift yields only marginal contrastive improvement but progressively degrades structural information. This transition clarifies the mechanism by which excessive contrastive optimization leads to contrastive overfitting.

Guided by these findings, in \cref{sec:method} we propose a Progress-Adaptive REgulation ({\method}) method that dynamically controls encoder updates according to the marginal return of contrastive optimization. Specifically, {\method} measures the contrastive gain achieved per unit representation drift and uses this signal to regulate the update strength during training. When the marginal return remains high, the encoder largely follows standard contrastive optimization; as the return diminishes, {\method} progressively suppresses further representation movement, thereby reducing unnecessary structural degeneration in the low-contrastive-return regime. The resulting mechanism is architecture-agnostic, and can be readily integrated into existing GCL methods without additional hyperparameter tuning.

We highlight \emph{our contributions} as follows:
\begin{itemize}[leftmargin=1em]
	\item {We identify and empirically reveal \emph{contrastive overfitting} in GCL, a phenomenon in which further reductions in the contrastive loss can progressively degrade downstream representation quality.\fulljustify}

	\item {We theoretically characterize a topology-independent optimum of InfoNCE-based GCL, and show that reduced structural information affects structure-dependent downstream tasks. We empirically validate these findings and further reveal the optimization dynamics of contrastive overfitting.\fulljustify}

	\item {We propose {\method}, a simple yet effective method that dynamically adjusts contrastive optimization according to training progress, providing a general and architecture-agnostic mechanism for mitigating contrastive overfitting and enhancing the robustness of existing GCLs to hyperparameters.\fulljustify}

\end{itemize}

\section{Preliminaries}
% Lily polished
\textbf{Notations.}
{Let $\gG=(\mathcal{V},\mathcal{E},\rmX,\rmY)$ denote an undirected graph, where $\mathcal{V}=\{v_i\}_{i=1}^{N}$ is the node set, $\mathcal{E}\subseteq\mathcal{V}\times\mathcal{V}$ is the edge set, $\rmX\in\sR^{N\times D}$ is the node attribute matrix, and $\rmY\in\{1,\dots,K\}^{N}$ denotes node labels. Let $\rmA\in\{0,1\}^{N\times N}$ denote the adjacency matrix and $\mathcal{N}_i=\{j\vert(v_i,v_j) \in \mathcal{E}\}$ denote the first-order neighborhood of node $v_i$. GNN encoder $f_\theta: (\{0,1\}^{N\times N}, \sR^{N\times D}) \rightarrow \sR^{N\times d}$ maps a given graph $(\rmA,\rmX)$ to its node representation matrix $\rmZ \in \sR^{N\times d}$. The $i$-th row of $\rmZ$, denoted as $z_i\in\sR^d$, is the normalized representation of node $v_i$, i.e., $\|z_i\|_2=1$. Let $\gG^{1}$ and $\gG^{2}$ be two augmented views of $\gG$, and their corresponding node representations produced by $f_\theta$ be $\rmZ^{1}$ and $\rmZ^{2}$.\fulljustify}

\textbf{Graph contrastive learning.}
GCL learns node representations by contrasting different augmented views of a graph. A common approach is to pull representations of the same node across views closer together while pushing representations of different nodes apart. Consider $z_i^{1}$ as the anchor and $z_i^{2}$ as its positive counterpart from the other view. Let $\tau$ be the temperature coefficient. Since the similarity between two representations is measured by $\phi(z_i,z_j)=z_i^\top z_j$ for normalized representations, the positive and negative terms are respectively defined as $P_i := \exp ( \phi(z_i^{1}, z_i^{2} ) / \tau )$ and $ N_i := \sum_{j \neq i} \exp ( \phi(z_i^{1}, z_j^{2}) / \tau ) + \sum_{j \neq i} \exp ( \phi(z_i^{1}, z_j^{1}) / \tau )$, following the widely used InfoNCE-based GCL objective in GRACE \citep{zhu2020deep}.
The corresponding directional contrastive loss is
\begin{equation}
	\label{eq:infonce2}
	\mathcal{L}(z_i^{1},z_i^{2}) = -\log\frac{P_i}{P_i+N_i} = \log\left(1+\frac{N_i}{P_i}\right).
\end{equation}
The reverse-direction loss $\mathcal{L}(z_i^{2},z_i^{1})$ is defined symmetrically. Averaging the two directions over all $N$ nodes gives the GCL optimization objective:
\begin{equation}
	\label{eq:infonce1} \mathcal{L}_{\mathrm{con}} = \frac{1}{2N} \sum_{i=1}^{N} \left[ \mathcal{L}(z_i^{1},z_i^{2}) + \mathcal{L}(z_i^{2},z_i^{1}) \right].
\end{equation}

\section{Theoretical Analysis and Empirical Investigation}
\label{sec:theory}

In this section, we first provide theoretical analyses that (i) characterize the geometry of GCL optima and derive conditions under which approaching this optimum limits graph-dependent structural alignment, and (ii) connect structural dependence to downstream performance. All proofs are provided in \cref{app-sec:proof}.
{We then conduct exploratory experiments to assess the prevalence of contrastive overfitting and empirically validate the implications of our theoretical analysis. These experiments further reveal the optimization dynamics underlying contrastive overfitting. Specifically, by jointly tracking contrastive loss reduction and representation drift, we identify two distinct learning stages: a high-marginal-return stage of effective representation learning and a low-marginal-return stage characterized by contrastive overfitting. These findings motivate the design of our method.\fulljustify}

\subsection{Topology-Independent Optimal Geometry of GCL}
Unlike conventional independent data instances, nodes in a graph are inherently interconnected through graph topology.
Informative node representations therefore typically integrate two complementary sources of information: intrinsic node attributes and structural information arising from node relations and positions in the graph.
	{Such structural dependencies constitute a fundamental inductive bias in graph representation learning. Standard instance-level contrastive objectives, however, do not explicitly preserve this bias.
		InfoNCE aligns the same node across augmented views while separating different nodes irrespective of structural relations. Although instance-level uniformity is generally desirable in conventional contrastive learning \citep{wang2020understanding}, it may conflict with the relational nature of graph data. The following theorem characterizes the geometry favored by InfoNCE.\fulljustify}

\begin{tcolorbox}[theorybox]
	\begin{restatable}[Topology-Independent Regular-Simplex Optimum]{theorem}{thma}
		\label{thm:simplex}
		If $N\geq 2$, $d\geq 1$ and $\tau>0$, then
		$
			% \label{eq:finite_dim_contrastive_bound}
			\mathcal{L}_{\mathrm{con}}
			\geq \log\bigg[1+2(N-1) \exp\Big(-\frac{N}{(N-1)\tau}\Big)\bigg]
			+ C_{N,d,\tau},
		$
		where
		$
			C_{N,d,\tau}
			=
			e^{-2/\tau}
			\min\big\{
			\frac{1}{\tau},
			\frac{1}{2\tau^2}
			\big\}
			\big[
				\frac{1}{d}-\frac{1}{N-1}
				\big]_+
		$
		and $[x]_+=\max\{x,0\}$.
		When $d \ge N-1$, the equality holds iff
		$z_i^1=z_i^2=z_i$ and
		$z_i^\top z_j=-1/(N-1)$ for any $i, j \in [N]$ satisfying $i \neq j$.
	\end{restatable}
\end{tcolorbox}

{\cref{thm:simplex} characterizes the topology-agnostic geometry favored by the InfoNCE objective. When $d \ge N-1$, $C_{N,d,\tau} = 0$ and the optimum is exactly an aligned regular simplex in which all distinct nodes are equidistant regardless of their structural relations. When $d < N-1$, dimensional constraints impose a strictly positive gap above the ideal simplex loss, while the objective still encourages instance separation without explicitly preserving graph topology. Thus, continued contrastive optimization tends to promote increasingly uniform separation among node representations, potentially weakening topology-induced similarities.
This result is closely related to the alignment--uniformity perspective on contrastive learning \citep{wang2020understanding,yan2024towards}. While \citet{wang2020understanding} analyze contrastive learning as the number of negative samples approaches infinity, we characterize the exact optimal representation geometry for a finite set of nodes.\fulljustify}
\begin{tcolorbox}[theorybox]
	\begin{definition}[Structural Alignment]\label{def:structure_alignment}
		Let $\rmM=\rmM^\top$ be a normalized graph-dependent matrix with $\rmM_{ii}=0$, $\sum_{i,j}\rmM_{ij}=0$, and $\|\rmM\|_F=1$. Define the structural alignment of embeddings $\rmZ$ as
		\begin{equation}
			Q_\rmM(\rmZ):=\left|\left\langle \rmM,\frac{\rmZ \rmZ^\top}{N}\right\rangle_F\right|, \quad
			\langle \rmB,\rmC\rangle_F:=\operatorname{tr}(\rmB^\top \rmC).
			\label{eq:app-structural-score}
		\end{equation}
	\end{definition}
\end{tcolorbox}
\begin{tcolorbox}[theorybox]
	\begin{corollary}[Contrastive Convergence Limits Structural Alignment]
		\label{cor:app-degeneration}
		Let $\rmZ_t, \rmZ_t^1, \rmZ_t^2$ denote the normalized embeddings
		of the original graph and its two augmented views at epoch $t$,
		respectively. Let
		$
			r_t := \frac{\|\rmZ_t-\rmZ_t^1\|_F}{\sqrt N}
		$,
		$
			c_\tau := e^{-2/\tau}\min\{\tau^{-1},(2\tau^2)^{-1}\}
		$, and let
		$
			\Delta_t := \mathcal L_{\mathrm{con}}(\rmZ_t^1,\rmZ_t^2)
			- \log [1+2(N-1)\exp(-\frac{N}{(N-1)\tau})]
		$
		denote the gap between the current loss and the ideal simplex loss.
		Then the structural alignment of $\rmZ_t$ satisfies
		$
			Q_\rmM(\rmZ_t) \leq 2\sqrt{\frac{\Delta_t}{c_\tau}}+2r_t.
		$
	\end{corollary}
\end{tcolorbox}

{Building on \cref{thm:simplex,def:structure_alignment}, \cref{cor:app-degeneration} shows how approaching the ideal simplex weakens previously learned structural alignment. At this optimum, all distinct node pairs share the same similarity, so pairwise similarity cannot distinguish graph connections. Therefore, previously learned structural alignment must eventually decrease as representations approach this geometry.\fulljustify}

\subsection{Structure Dependence Determines the Harm of Contrastive Overfitting}

{The topology-independent geometry characterized in \cref{thm:simplex,cor:app-degeneration} suggests that contrastive optimization may lead to a loss of structural information. The impact of this loss on downstream performance, however, depends on the extent to which the downstream task relies on graph structure beyond node attributes. Let $Y$, $S$, and $U$ denote the label, structural information, and attributes of a uniformly sampled node, respectively. We formalize this dependence as follows.\fulljustify}
\begin{tcolorbox}[theorybox]
	\begin{definition}[Structure Dependence]
		\label{def:structure_dependence} The structure dependence of the downstream task is defined as
		\begin{equation}
			\Delta_{\mathrm{str}} :=I(Y;S \vert U) =H(Y \vert U)-H(Y \vert S,U).
		\end{equation}
	\end{definition}
\end{tcolorbox}
{$\Delta_{\mathrm{str}}$ is essentially the label information provided by graph structure beyond node attributes. A larger $\Delta_{\mathrm{str}}$ therefore indicates a more structure-dependent downstream task. Let $Z$ be the embedding variable and $W$ be an observation. The Bayes-optimal log-loss of $W$ is defined as $\mathcal{R}^*_{\mathrm{log}}(W):= \inf_{p(\cdot\vert W)} \mathbb{E} [-\log p(Y \vert W)] $. Based on these, we construct the following theorem.\fulljustify}

\begin{tcolorbox}[theorybox]
	\begin{restatable}[Structural Degeneration Hurts Structure-Dependent Tasks]{theorem}{thmb}
		\label{thm:structure_dependence}
		Assume $Y $$ \perp $$Z $ when given $S$ and $U$, and $I(Z;S\vert U)\leq\epsilon$, then $\mathcal{R}^*_{\mathrm{log}}(Z) -\mathcal{R}^*_{\mathrm{log}}(S,U) \geq\Delta_{\mathrm{str}}-\epsilon$.
	\end{restatable}
\end{tcolorbox}

{In \cref{thm:structure_dependence}, $\mathcal{R}^*_{\mathrm{log}}(Z)$ denotes the minimum expected log-loss achievable using only the learned representation $Z$, while $\mathcal{R}^*_{\mathrm{log}}(S,U)$ denotes the corresponding minimum given both graph structure and node attributes. The theorem establishes a lower bound of $\Delta_{\mathrm{str}}-\epsilon$ on the gap between these two risks.
When $\Delta_{\mathrm{str}}$ is large and $\epsilon$ is small, the theorem guarantees a substantial performance gap, highlighting the importance of preserving structural information for structure-dependent downstream tasks.
Conversely, when $\Delta_{\mathrm{str}}$ is small, the downstream task depends only weakly on graph structure, and the bound alone does not imply a substantial performance gap, even under severe structural degradation.\fulljustify}

\subsection{Empirical investigations} \label{sec:optimization_dynamics}
\begin{figure}[!h]
	\vspace{-15pt}
	\centering
	\subfloat[Performance degradation\label{fig:performance_degradation}]{
		\includegraphics[scale=0.37]{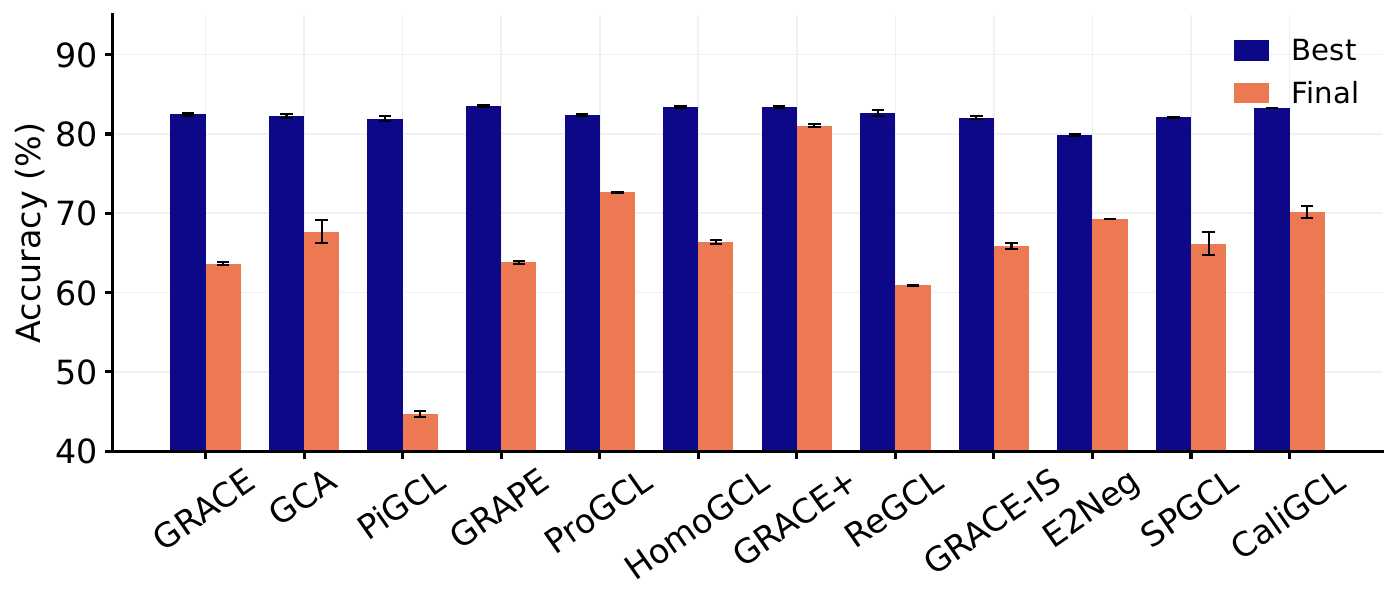}
	}
	\hfil
	\subfloat[Representation drift\label{fig:embedding_shift}]{
		\includegraphics[scale=0.37]{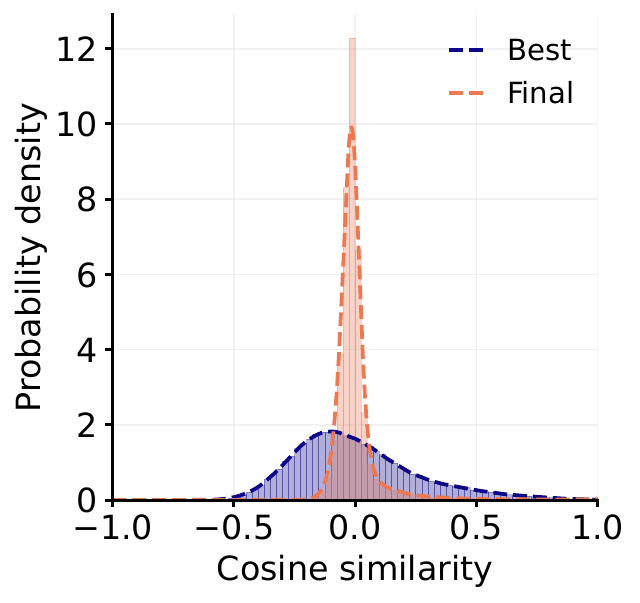}
	}
	\vspace{-1mm}
	\caption{Contrastive overfitting on Cora across GCL methods.}
	\label{fig:performance_gap}
	\vspace{-5mm}
\end{figure}

{\textbf{Observation 1: Contrastive overfitting is widespread and accompanied by uniform node separation.}
We evaluate twelve representative InfoNCE-based GCL methods in \cref{fig:performance_degradation}, all methods exhibit clear degradation from their best intermediate representations to the final ones. Notably, this pattern persists across methods targeting different limitations of GCL, suggesting that improving peak representation quality alone does not resolve the late-stage mismatch between contrastive optimization and downstream performance.
Meanwhile, \cref{fig:embedding_shift} shows that the initially broad distribution of pairwise node similarities becomes sharply concentrated as GRACE training progresses on Cora. This pattern is qualitatively consistent with the instance-separation tendency characterized in \cref{thm:simplex}, whereby pairwise similarities become increasingly uniform as optimization proceeds.\fulljustify}

\begin{figure}[h]
	\vspace{-13pt}
	\centering
	\subfloat[sbm-community\label{fig:sbm-c}]{\includegraphics[scale=0.37]{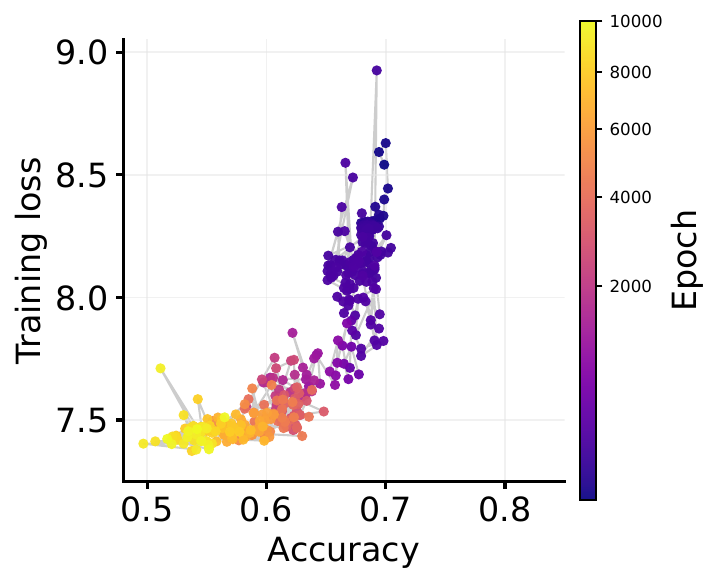}} \hfil
	\subfloat[sbm-feature\label{fig:sbm-f}]{\includegraphics[scale=0.37]{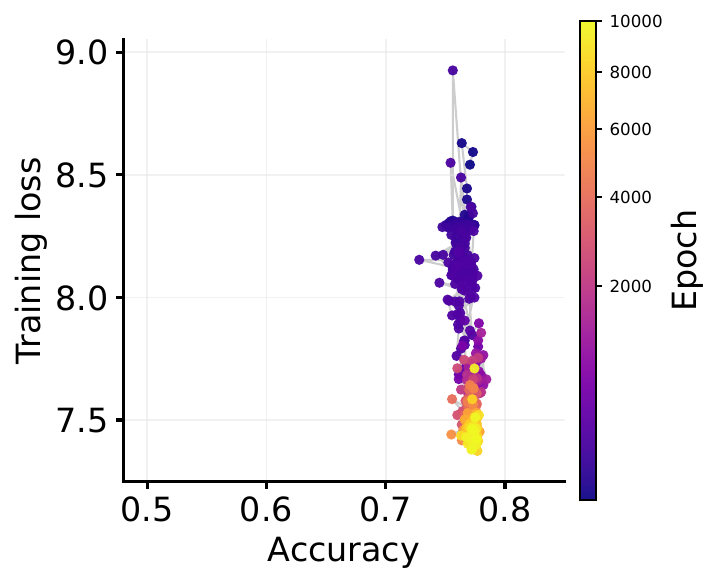}} \hfil
	\subfloat[sbm-mix\label{fig:sbm-m}]{\includegraphics[scale=0.35]{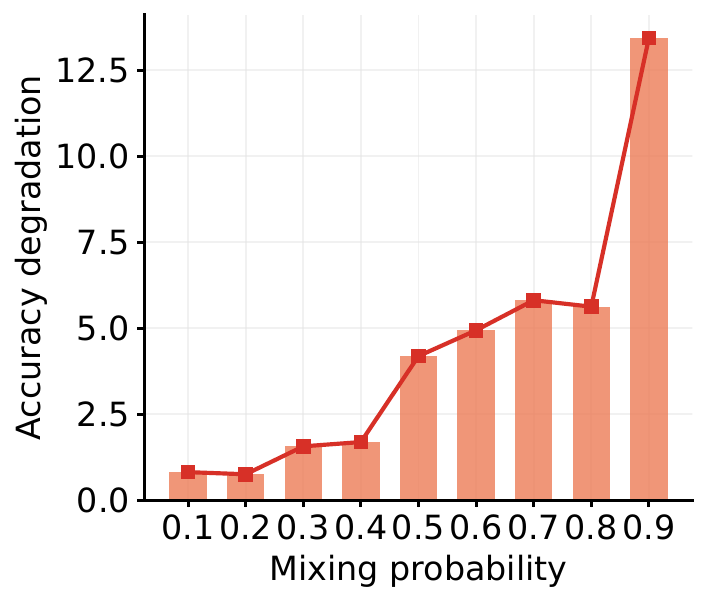}}
	\vspace{-1mm}
	\caption{Contrastive overfitting under varying degrees of structure dependence.}
	\label{fig:sbm-soft}
	\vspace{-10pt}
\end{figure}

\textbf{Observation 2: Performance degradation from contrastive overfitting increases with structure dependence.}
To isolate the effect of structure dependence, we construct two node classification tasks on the same synthetic SBM graph. The two tasks differ only in their labels, which are determined by community membership for \textbf{sbm-community} and Gaussian component membership for \textbf{sbm-feature}. We provide a detailed description and visualization of the synthetic SBM graph in \cref{sec:ex_vis}.
{As shown in \cref{fig:sbm-c,fig:sbm-f}, \textbf{sbm-community} exhibits pronounced contrastive overfitting, with accuracy declining as the contrastive loss decreases, whereas accuracy remains nearly constant for \textbf{sbm-feature}. We construct mixed tasks by sampling each node's label from either task, with the mixing probability controlling structure dependence. As shown in \cref{fig:sbm-m}, accuracy degradation increases with structure dependence. This trend is consistent with the theoretical prediction of \cref{thm:structure_dependence}.\fulljustify}

{We further examine whether the same pattern holds on real-world datasets.
Since exact computation of $\Delta_{\mathrm{str}}$ in \cref{def:structure_dependence} is intractable in practice, we use the accuracy gap between a GCN and its counterpart MLP as an empirical proxy of the structure dependence. The two models share the same depth, hidden dimensions, activation functions, and parameter count, with the MLP replacing graph propagation by the identity operation. As shown in \cref{tab:mlp_vs_gcn}, datasets with severe contrastive overfitting (Cora, CiteSeer, and PubMed) show large GCN--MLP gaps, whereas those with mild overfitting (Am-Photo, Am-Computer, and Wiki-CS) show much smaller gaps.\fulljustify}

\begin{table}[ht]
%\rowcolors{2}{white}{gray!10}
	\vspace{-3mm}
	\centering
	\caption{Contrastive overfitting and empirical structural dependence.}
	\vspace{-1mm}
	\resizebox{\linewidth}{!}{
	\setlength{\tabcolsep}{0.45cm}
		\begin{tabular}{ccccccc} 
			\toprule
			 Method & Cora & CiteSeer & PubMed  & Am-Photo & Am-Computer & Wiki-CS \\ 
			\midrule
			
			$\text{GRACE}_\text{Best}$ 
			&${82.48}_{\pm 0.15}$&${72.48}_{\pm 0.40}$&${80.78}_{\pm 0.10}$&${93.24}_{\pm 0.18}$&${88.64}_{\pm0.06}$& ${79.64}_{\pm0.04}$\\
			
			$\text{GRACE}_\text{Final}$ & ${63.66}_{\pm 0.19}$& ${50.82}_{\pm 0.34}$& ${62.33}_{\pm 0.13}$&${89.84}_{\pm 0.01}$& ${87.43}_{\pm0.03}$& ${78.84}_{\pm0.10}$ \\
			
			\rowcolor{gray!10}
			{Accuracy Degradation} & $18.82 (\downarrow)$ & $21.66 (\downarrow)$& $18.45 (\downarrow)$& $3.40 (\downarrow)$& $1.21 (\downarrow)$& $0.80 (\downarrow)$ \\
			
			\midrule
			
			$\text{Supervised}_\text{MLP}$ & ${51.05}_{\pm0.85}$ &${50.30}_{\pm1.17}$&${64.90}_{\pm0.59}$&${87.39}_{\pm0.47}$&${80.84}_{\pm0.22}$&${74.72}_{\pm0.11}$ \\
			
			$\text{Supervised}_\text{GCN}$ &${80.69}_{\pm0.70}$ &${70.41}_{\pm0.83}$&${79.41}_{\pm0.25}$&${92.96}_{\pm0.10}$&${88.33}_{\pm0.19}$&${80.38}_{\pm0.16}$ \\
			
			\rowcolor{gray!10}
			 $\Delta_\text{str}$ (Proxy) &$29.64 (\uparrow)$&$20.11 (\uparrow)$&$14.51 (\uparrow)$&$5.57 (\uparrow)$&$7.49 (\uparrow)$&$5.66 (\uparrow)$ \\
			
			\bottomrule
		\end{tabular}
	}
	\label{tab:mlp_vs_gcn}
	\vspace{-3mm}
\end{table}

\begin{figure}[t]
	\vspace{-10pt}
	\centering
	\subfloat[Training dynamics\label{fig:smoothness}]{\includegraphics[scale=0.30]{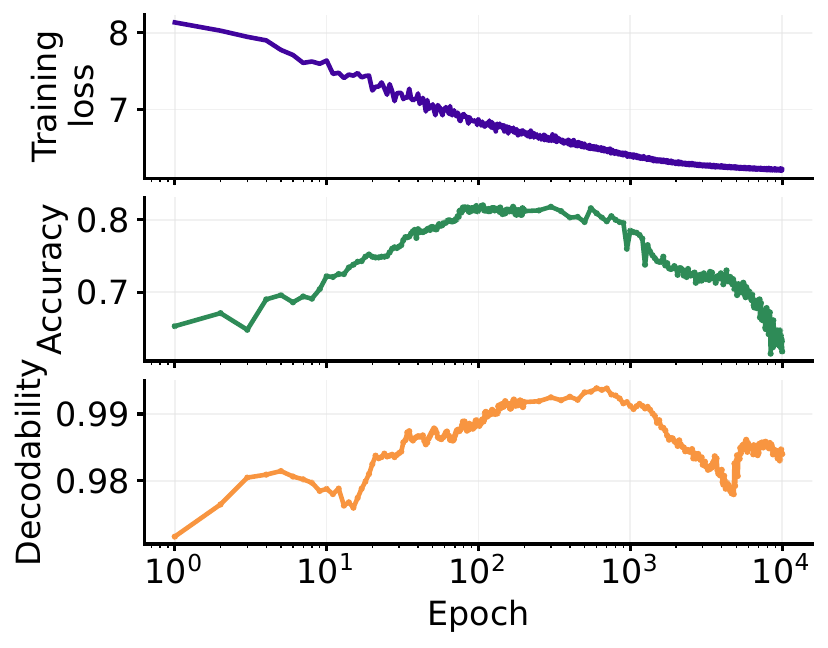}} \hfil
	\subfloat[Marginal return and accuracy\label{fig:stages}]{\includegraphics[scale=0.30]{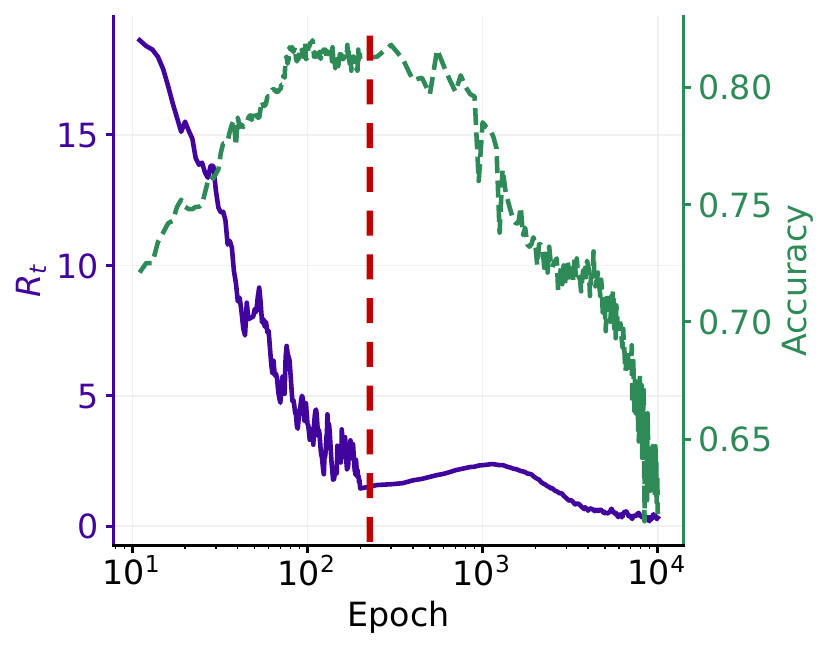}}\hfil
	\subfloat[Cumulative trajectory\label{fig:cumulative}]{\includegraphics[scale=0.32]{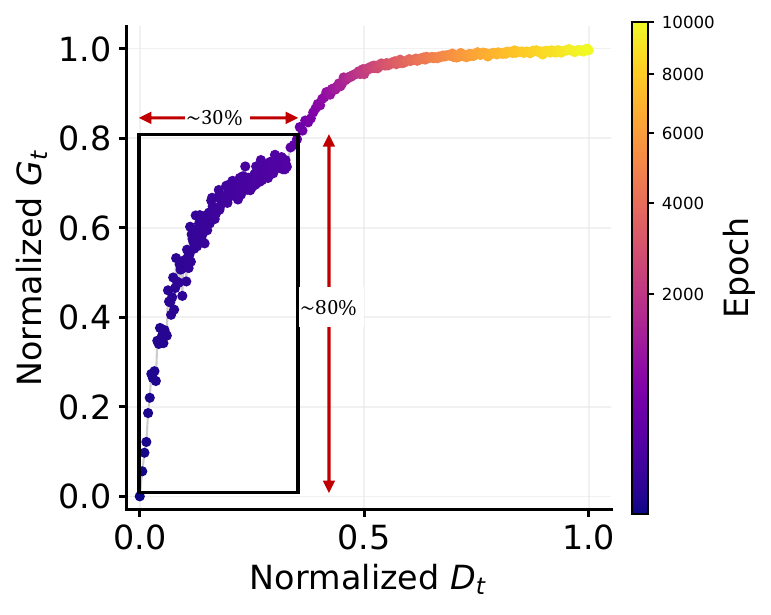}}
	\vspace{-2mm}
	\caption{Optimization dynamics underlying contrastive overfitting on Cora.}
	\label{fig:optimization_dynamics}
	\vspace{-6mm}
\end{figure}

\textbf{Observation 3: Contrastive optimization transitions from structural learning to structural degeneration.}
Since there is no direct metric for quantifying how much structural information is encoded into node representations, we use \emph{structural decodability} as an empirical proxy. We treat graph edges as positive pairs and randomly sample an equal number of non-edges as negative pairs. We then train a low-rank bilinear structural probe that assigns each node pair $(v_i,v_j)$ a score
\begin{equation}
	s_{ij}
	=
	\hat{z}_i^\top
	\rmP
	\operatorname{diag}(\rva)
	\rmP^\top
	\hat{z}_j
	+b,
\end{equation}
where $\hat{z}_i$ and $\hat{z}_j$ denote the normalized node representations, $\rmP$ is a low-rank projection matrix, and $\rva$ contains learnable weights for the projected dimensions. {The probe is evaluated on unseen node pairs using ROC-AUC. A higher AUC indicates that graph adjacency can be more accurately recovered from the learned representations, suggesting stronger preservation of structural information.
		As shown in \cref{fig:smoothness}, structural decodability and downstream accuracy exhibit highly consistent dynamics: both increase during early training and progressively decrease under continued contrastive optimization, while the contrastive loss keeps decreasing. This suggests that GCL initially learns useful structural representations, but excessive optimization gradually degrades the encoded structural information, accompanying the observed downstream degradation.\fulljustify}

We further investigate how the efficiency of contrastive optimization evolves during training.
Let $\mathcal{L}_t$ and $\rmZ_t$ (obtained by encoding the original graph) denote the contrastive loss and node representations at iteration $t$. We define the \emph{contrastive gain} and \emph{representation drift} as
\begin{equation}
	B_t
	:=
	[\mathcal{L}_{t-1}-\mathcal{L}_t]_+,
	\quad
	C_t
	:=
	\frac{\|\rmZ_t-\rmZ_{t-1}\|_F}{\sqrt{N}}.
\end{equation}
$B_t$ measures the reduced contrastive loss, $C_t$ measures the corresponding representation drift. We then define the \emph{marginal contrastive return} as
\(
R_t
:=
B_t / C_t,
\)
which measures the contrastive improvement obtained per unit representation drift. A large $R_t$ therefore indicates an efficient optimization stage, whereas a small $R_t$ indicates that further representation movement yields only marginal contrastive improvement.
We further define the cumulative contrastive gain and representation drift as $G_t := \mathcal{L}_0-\mathcal{L}_t,$ and $D_t := \sum_{k=1}^{t} C_k$.
As shown in \cref{fig:stages}, the optimization process exhibits two distinct regimes. In the early high-return regime, a small amount of representation movement produces substantial contrastive gain, corresponding to a large $R_t$ (EMA-smoothed). As training proceeds, $R_t$ rapidly decreases and remains low, indicating that continued representation drift produces increasingly marginal contrastive improvement. The cumulative trajectory $(D_t,G_t)$ in \cref{fig:cumulative} exhibits the same pattern.
We also visualize representation drift trajectories in \cref{sec:ex_vis}. The embeddings quickly become class-separated, but excessive optimization later pulls them back together and weakens the learned class structure. This also explains the nonlinear relationship between representation drift and loss reduction shown in \cref{fig:stages,fig:cumulative}.
We also explore representative non-InfoNCE GCL methods in \cref{sec:exp_noninfo} to assess whether our observations generalize across contrastive objectives.

\section{\method: Progress--Adaptive Regulation}
\label{sec:method}

{Our investigation in \cref{sec:optimization_dynamics} reveals that continued GCL optimization eventually enters a low-return regime, where representation drift yields little additional contrastive gain while structural information continues to degrade. This observation motivates a simple principle: preserve encoder updates while contrastive optimization remains both effective and productive, and progressively suppress them as the optimization progress diminishes. Based on this principle, we propose a simple yet effective Progress-Adaptive REgulation (\method) method, which dynamically regulates encoder updates according to the evolving contrastive training dynamics.\fulljustify}

\textbf{Contrastive progress estimation.}
\label{sec:progress_signal}
We quantify contrastive progress using the contrastive gain $B_t$, representation drift $C_t$, and marginal contrastive return $R_t$ defined in \cref{sec:optimization_dynamics}. To mitigate iteration-level fluctuations, we compute exponential moving averages (EMAs) of $B_t$ and $C_t$:
\begin{equation}
	\bar B_t := \mu\bar B_{t-1}+(1-\mu)B_t,
	\quad
	\bar C_t := \mu\bar C_{t-1}+(1-\mu)C_t,
	\label{eq:ema_progress}
\end{equation}
where $\mu\in[0,1)$ is the smoothing coefficient (fixed $0.9$). The smoothed marginal contrastive return is
\begin{equation}
	\bar R_t := \frac{\bar B_t}{\bar C_t+\epsilon},
	\label{eq:r_t}
\end{equation}
{where $\epsilon>0$ is a small constant introduced for numerical stability (fixed as $10^{-12}$ in experiments).\fulljustify}

\textbf{Progress-adaptive regulation.}
\label{sec:adaptive_regulation}
We formulate the choice of encoder update strength at each iteration as a per-step regulation process, where the update strength is adaptively determined by the current contrastive singal.
Specifically, we regulate the encoder update according to both marginal return and contrastive gain.
We define the encoder update strength as
\begin{equation}
	w_t := \min\{\bar R_t, 1\} \times \min\{\bar B_t, 1\}.
	\label{eq:update_weight}
\end{equation}

\begin{wrapfigure}{r}{0.60\textwidth}
	\vspace{-12pt}
	\centering
	\includegraphics[width=\linewidth]{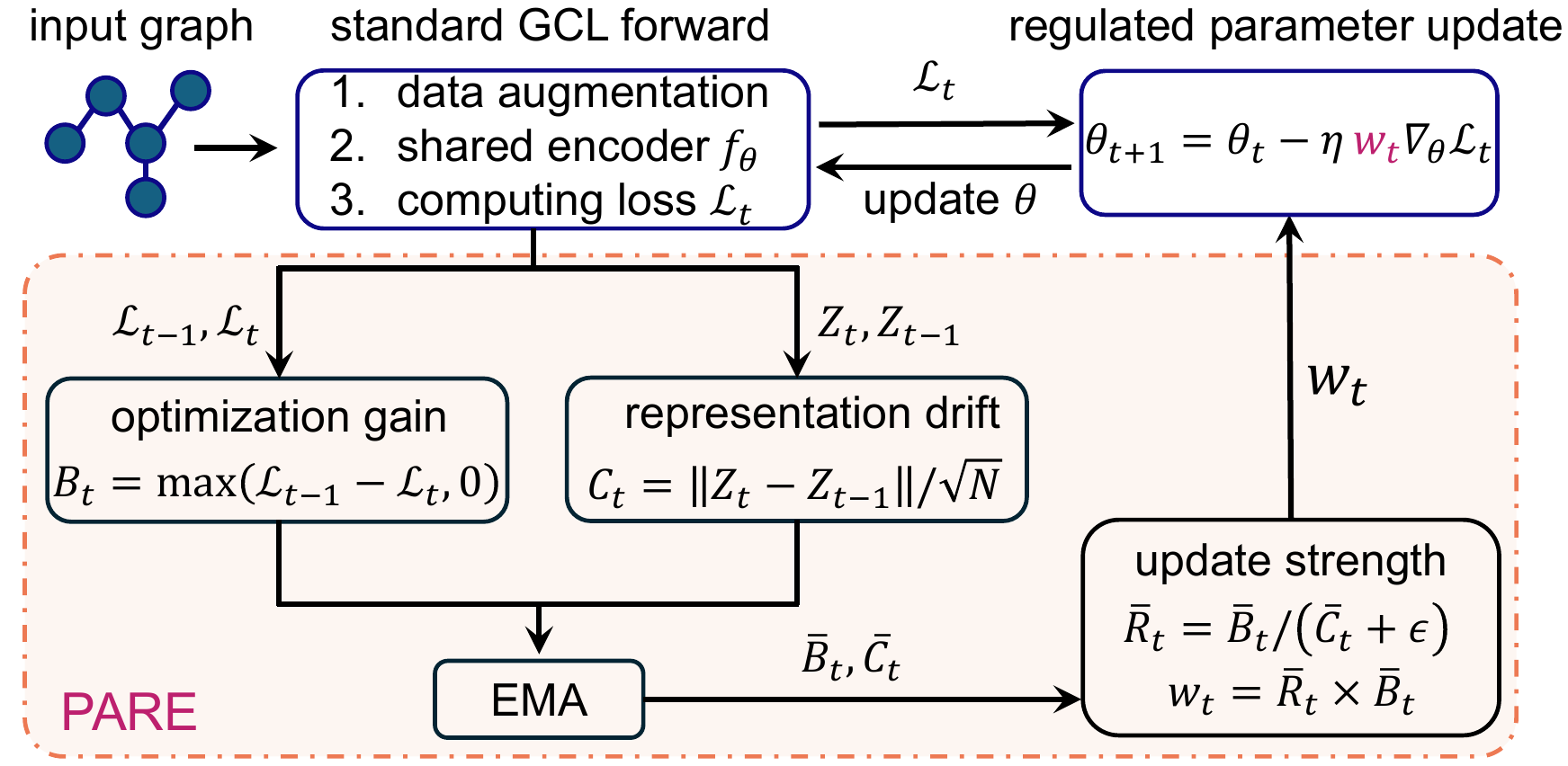}
	\vspace{-15pt}
	\caption{Overall workflow of {\method} in GCL.}
	\label{fig:flow}
	\vspace{-2pt}
\end{wrapfigure}

Here, $\bar R_t$ measures the recent contrastive improvement per unit representation drift, while $\bar B_t$ measures the magnitude of the recent improvement. Their product assigns a large update strength when the optimization remains both efficient and productive. The clipping operation ensures that {\method} never amplifies the base update.
\begin{equation}
	\theta_{t+1}
	=
	\theta_t
	-
	\eta w_t
	\nabla_{\theta}\mathcal{L}_{\mathrm{con}}(\theta_t),
	\label{eq:adaptive_update}
\end{equation}
where $\eta$ is the base learning rate.
	{As either contrastive gain or marginal return decreases, their product decreases and {\method} progressively suppresses further encoder movement.
		\cref{fig:flow} summarizes how {\method} combines contrastive gain and representation drift through EMA smoothing to compute the weight $w_t$ and regulate encoder updates. Beyond regulating individual updates, {\method} also provides bounded cumulative representation drift as follow.\fulljustify}

\begin{tcolorbox}[theorybox]
	\begin{restatable}[Bounded Cumulative Representation Drift by {\method}]{theorem}{thmc}
		\label{thm:pare_drift}
		Assume that: (i) $\mathcal L_{\mathrm{con}}(\theta)$ is a fixed,
		$\beta$-smooth objective bounded below by $F_{\mathrm{low}}$;
		(ii) $\theta\mapsto Z(\theta)/\sqrt N$ is $K$-Lipschitz for a fixed input.
		Let $F_t:=\mathcal L_{\mathrm{con}}(\theta_t)$.
		Consider the update in \cref{eq:adaptive_update} with $0< \eta \le 1 / \beta$ and
		$B_t=[F_{t-1}-F_t]_+$.
		%and the nonnegative EMA statistics in \cref{eq:ema_progress}.
		For any $s\ge1$, for all $t\ge s$,
		then
		$
			\sum_{t=s+1}^{\infty}C_t
			\le
			K\sqrt{2\eta }
			\bigg(
			F_s-F_{\mathrm{low}}
			+\frac{\bar B_s}{2(1-\mu)}
			\bigg).
		$
	\end{restatable}
\end{tcolorbox}

{\cref{thm:pare_drift} provides a trajectory-level interpretation of {\method}. Under standard smoothness conditions, the total future representation movement remains finite even when the number of optimization steps is unbounded. The bound becomes smaller when the remaining contrastive improvement, the residual EMA gain, or the marginal-return bound decreases. Thus, after optimization enters a low-gain and low-return regime, {\method} limits the additional representation movement induced by continued training. This result directly supports the design goal of suppressing late-stage representation drift.\fulljustify}

\begin{tcolorbox}[theorybox]
	\begin{corollary}[Structural Preservation under Bounded Drift]
		\label{cor:app-preservation}
		Let $\mathcal D_s$ be the upper-bound in \cref{thm:pare_drift}, and
		$
			\mathcal Z_Q^*:=\operatorname*{arg\,max}Q_M(Z)$
		$,
			\rho_Q(Z):=\inf_{\substack{Z^*\in\mathcal Z_Q^*}}
			\frac{\|Z-Z^*\|_F}{\sqrt N}.
		$
		Then, for every admissible $s\ge1$ and every $t\ge s$:
		$
			Q_M(Z_t) \ge Q_M(Z_s)-2\mathcal D_s
		$,
		$
			\rho_Q(Z_t) \le \rho_Q(Z_s)+\mathcal D_s.
		$
	\end{corollary}
\end{tcolorbox}

{Building on \cref{thm:pare_drift}, \cref{cor:app-preservation} shows how limiting representation drift helps preserve learned structural information. Once useful structural alignment has been acquired, its subsequent degradation is bounded in terms of cumulative representation drift. Thus, under the stated assumptions, {\method} can help preserve learned structure without explicitly monitoring structural alignment during training.\fulljustify}

\textbf{Practical advantages.}
{Since representation quality may deteriorate despite continued reductions in contrastive loss, identifying an appropriate stopping epoch without downstream labels is challenging. {\method} alleviates this difficulty by adaptively regulating encoder updates according to contrastive progress. As contrastive gain or marginal return diminishes, {\method} progressively suppresses unnecessary representation drift, reducing sensitivity to the choice of stopping epoch and helping preserve representation quality across different training durations and configurations. Moreover, {\method} requires neither downstream labels nor additional hyperparameter tuning, with the same regulation mechanism and fixed hyperparameters applied across all evaluated backbones and datasets.\fulljustify}

\section{Evaluation of {\method}}\label{sec:exp}
{In this section, we evaluate {\method} from four perspectives: (i) effectiveness in mitigating contrastive overfitting, (ii) robustness across training configurations, (iii) empirical support for the proposed structural preservation mechanism, and (iv) the individual contributions of its components.\fulljustify}

\begin{table}[h]
%\rowcolors{2}{white}{gray!10}
	\vspace{-3mm}
    \centering
    \caption{
    Node classification accuracy on Cora, CiteSeer and Am-Photo. \textbf{Best} and \underline{second best} results are highlighted. Oracle results served as an optimistic reference and are excluded from ranking.}
    \vspace{-1mm}
	\setlength{\tabcolsep}{0.3cm}
    \resizebox{\textwidth}{!}{
    \begin{tabular}{clcccccc>{\columncolor{gray!10}}c}
        \toprule
        Dataset&
         Method
        & Oracle
        & Final
        & + $\alpha$-ReQ
        & + RankMe
        & + LiDAR
        & + Contrast-Reg
        & + \method \\
        \midrule

        % ==================== Cora ====================
%        \multicolumn{8}{c}{\textbf{Cora}} \\
%        \midrule
		\multirow{12}{*}{\textbf{Cora}}&
        {GRACE} 
        & ${82.48}_{\pm0.15}$ 
        & ${63.66}_{\pm0.19}$ 
        & ${63.24}_{\pm0.38}$ 
        & ${63.66}_{\pm0.19}$ 
        & ${63.24}_{\pm0.38}$
        & $\underline{70.48}_{\pm0.21}$
        & $\boldsymbol{82.43}_{\pm0.09}$
         \\

        &GCA
        & ${82.30}_{\pm0.23}$ 
        & ${67.70}_{\pm1.47}$ 
        & ${67.70}_{\pm1.47}$ 
        & ${68.85}_{\pm0.62}$ 
        & ${67.41}_{\pm1.19}$
        & $\underline{72.32}_{\pm0.81}$
        & $\boldsymbol{82.21}_{\pm0.14}$
        \\
        
        &PiGCL
        & ${81.95}_{\pm0.34}$ 
        & ${44.68}_{\pm0.36}$ 
        & ${49.83}_{\pm0.16}$ 
        & ${44.68}_{\pm0.36}$ 
        & ${56.85}_{\pm0.38}$
        & $\underline{69.76}_{\pm0.32}$
        & $\boldsymbol{74.19}_{\pm0.34}$
        \\

        &GRAPE
        & ${83.53}_{\pm0.11}$ 
        & ${63.84}_{\pm0.19}$ 
        & ${64.56}_{\pm0.09}$ 
        & $\underline{81.59}_{\pm0.03}$ 
        & $\underline{81.59}_{\pm0.03}$
        & ${70.32}_{\pm0.42}$
        & $\boldsymbol{83.46}_{\pm0.31}$
        \\

        &ProGCL
        & ${82.36}_{\pm0.14}$ 
        & ${72.63}_{\pm0.11}$ 
        & ${77.60}_{\pm0.04}$ 
        & ${72.86}_{\pm0.16}$ 
        & ${73.02}_{\pm0.19}$
        & $\underline{78.31}_{\pm0.46}$
        & $\boldsymbol{81.63}_{\pm0.72}$
        \\

        &HomoGCL
        & ${83.40}_{\pm0.14}$ 
        & ${66.37}_{\pm0.22}$ 
        & ${70.49}_{\pm0.33}$ 
        & ${67.26}_{\pm0.16}$ 
        & ${66.12}_{\pm0.15}$
        & $\underline{72.25}_{\pm0.08}$
        & $\boldsymbol{82.02}_{\pm0.63}$
        \\

        &GRACE+
        & ${83.43}_{\pm0.09}$ 
        & ${81.02}_{\pm0.19}$ 
        & ${80.97}_{\pm0.06}$ 
        & ${81.02}_{\pm0.19}$ 
        & ${80.43}_{\pm0.11}$
        & $\underline{81.36}_{\pm0.27}$
        & $\boldsymbol{82.41}_{\pm0.08}$
        \\

        &ReGCL
        & ${82.64}_{\pm0.40}$ 
        & ${60.90}_{\pm0.00}$ 
        & $\underline{76.22}_{\pm0.27}$ 
        & ${60.74}_{\pm0.14}$ 
        & ${60.79}_{\pm0.07}$        
        & ${72.71}_{\pm0.50}$
        & $\boldsymbol{82.16}_{\pm0.09}$
        \\

        &GRACE-IS
        & ${82.05}_{\pm0.20}$ 
        & ${65.90}_{\pm0.36}$ 
        & ${65.90}_{\pm0.36}$ 
        & ${64.32}_{\pm0.91}$ 
        & ${64.63}_{\pm0.77}$        
        & $\underline{67.95}_{\pm0.26}$
        & $\boldsymbol{81.99}_{\pm0.08}$
        \\
		&E2Neg
        & ${79.86}_{\pm0.09}$
        & ${69.29}_{\pm0.03}$ 
        & ${67.24}_{\pm0.13}$ 
        & ${73.62}_{\pm0.10}$ 
        & ${74.24}_{\pm0.08}$ 
        & $\underline{76.74}_{\pm0.12}$
        & $\boldsymbol{77.93}_{\pm0.05}$\\
        &SPGCL
        & ${82.09}_{\pm0.08}$
        & ${66.18}_{\pm1.44}$ 
        & ${65.91}_{\pm1.42}$ 
        & ${76.63}_{\pm0.05}$ 
        & ${79.46}_{\pm0.09}$
        & $\underline{79.92}_{\pm0.24}$
        & $\boldsymbol{80.20}_{\pm0.00}$\\
        &CaliGCL
        & ${83.28}_{\pm0.04}$
        & ${70.16}_{\pm0.81}$ 
        & ${77.24}_{\pm0.08}$ 
        & ${77.24}_{\pm0.08}$ 
        & ${77.24}_{\pm0.08}$
        & $\underline{79.91}_{\pm0.03}$
        & $\boldsymbol{80.69}_{\pm0.03}$\\

        \midrule

        % ==================== CiteSeer ====================
%        \multicolumn{8}{c}{\textbf{CiteSeer}} \\
%        \midrule
        \multirow{12}{*}{\textbf{CiteSeer}}&
        GRACE
        & ${72.48}_{\pm0.40}$ 
        & ${50.82}_{\pm0.34}$ 
        & ${50.82}_{\pm0.34}$ 
        & ${50.82}_{\pm0.34}$ 
        & ${50.87}_{\pm0.36}$        
        & $\underline{61.28}_{\pm0.92}$
        & $\boldsymbol{72.38}_{\pm0.07}$
        \\

        &GCA
        & ${72.80}_{\pm0.30}$ 
        & ${45.20}_{\pm0.00}$ 
        & ${45.63}_{\pm0.05}$ 
        & ${45.20}_{\pm0.00}$ 
        & ${44.36}_{\pm0.52}$ 
        & $\underline{57.34}_{\pm0.09}$
        & $\boldsymbol{72.65}_{\pm0.44}$
         \\

        &PiGCL
        & ${71.57}_{\pm0.56}$ 
        & ${51.68}_{\pm0.14}$ 
        & ${50.22}_{\pm0.19}$ 
        & $\underline{70.08}_{\pm0.17}$ 
        & ${49.55}_{\pm0.26}$
        & ${59.92}_{\pm0.07}$       
        & $\boldsymbol{71.45}_{\pm0.37}$
        \\

        &GRAPE
        & ${73.03}_{\pm0.49}$ 
        & ${51.95}_{\pm0.52}$ 
        & ${53.47}_{\pm1.13}$ 
        & $\underline{71.57}_{\pm0.42}$ 
        & ${51.80}_{\pm0.57}$
        & ${63.22}_{\pm0.72}$
        & $\boldsymbol{73.03}_{\pm0.51}$
        \\

        &ProGCL
        & ${71.22}_{\pm1.11}$ 
        & ${67.48}_{\pm0.33}$ 
        & ${69.09}_{\pm0.78}$ 
        & ${69.09}_{\pm0.78}$
        & $\underline{69.45}_{\pm0.28}$ 
        & ${68.75}_{\pm0.39}$
        & $\boldsymbol{70.26}_{\pm0.73}$
        \\

        &HomoGCL
        & ${73.41}_{\pm0.57}$ 
        & ${55.14}_{\pm1.04}$ 
        & ${58.05}_{\pm1.06}$ 
        & $\underline{67.92}_{\pm0.53}$ 
        & ${57.34}_{\pm0.86}$ 
        & ${59.86}_{\pm0.75}$
        & $\boldsymbol{73.01}_{\pm0.78}$
        \\

        &GRACE+
        & ${72.73}_{\pm0.25}$ 
        & ${71.79}_{\pm0.52}$ 
        & ${70.84}_{\pm0.23}$ 
        & $\underline{71.87}_{\pm0.42}$ 
        & ${71.15}_{\pm1.20}$ 
        & ${70.82}_{\pm0.67}$
        & $\boldsymbol{72.39}_{\pm0.34}$
        \\

        &ReGCL
        & ${70.85}_{\pm0.13}$ 
        & ${54.78}_{\pm0.04}$ 
        & ${68.52}_{\pm0.47}$ 
        & ${54.52}_{\pm0.06}$ 
        & ${68.65}_{\pm0.85}$ 
        & $\underline{69.72}_{\pm0.80}$
        & $\boldsymbol{70.57}_{\pm1.37}$
        \\

        &GRACE-IS
        & ${72.18}_{\pm0.72}$ 
        & ${47.16}_{\pm0.09}$ 
        & ${46.70}_{\pm0.00}$ 
        & ${47.16}_{\pm0.09}$ 
        & ${46.54}_{\pm0.12}$ 
        & $\underline{60.42}_{\pm0.15}$
        & $\boldsymbol{71.66}_{\pm0.77}$
        \\
		&E2Neg
        & ${71.11}_{\pm0.36}$
        & ${64.93}_{\pm0.27}$ 
        & ${63.29}_{\pm0.46}$ 
        & ${68.07}_{\pm0.49}$ 
        & ${67.03}_{\pm0.38}$
        & $\underline{70.18}_{\pm0.38}$
        & $\boldsymbol{70.40}_{\pm0.34}$\\
        &SPGCL
        & ${71.60}_{\pm0.52}$
        & ${42.86}_{\pm0.39}$ 
        & ${54.16}_{\pm0.19}$ 
        & ${42.86}_{\pm0.39}$ 
        & ${42.86}_{\pm0.39}$
        & $\underline{59.17}_{\pm0.22}$
        & $\boldsymbol{71.23}_{\pm0.53}$ \\
        &CaliGCL
        & ${68.98}_{\pm0.46}$
        & ${54.25}_{\pm0.24}$ 
        & $\boldsymbol{70.68}_{\pm0.04}$ 
        & ${59.93}_{\pm0.09}$ 
        & ${66.99}_{\pm1.12}$
        & ${59.49}_{\pm0.31}$
        & $\underline{69.60}_{\pm0.00}$\\
        \midrule

        %		\multicolumn{8}{c}{\textbf{Am-Photo}} \\
%        \midrule
		\multirow{12}{*}{\textbf{Am-Photo}}&
        GRACE
        & ${93.24}_{\pm0.18}$ 
        & ${89.84}_{\pm0.01}$ 
        & ${91.54}_{\pm0.01}$ 
        & ${89.80}_{\pm0.03}$ 
        & ${89.63}_{\pm0.02}$
        & $\underline{92.55}_{\pm0.00}$
        & $\boldsymbol{93.20}_{\pm0.00}$ \\

        &GCA
        & ${91.78}_{\pm0.01}$ 
        & ${86.99}_{\pm0.05}$ 
        & ${88.57}_{\pm0.01}$ 
        & ${90.21}_{\pm0.30}$ 
        & ${88.81}_{\pm0.01}$
        & $\underline{91.10}_{\pm0.02}$
        & $\boldsymbol{91.32}_{\pm0.00}$ \\

        &PiGCL
        & ${92.86}_{\pm0.00}$ 
        & ${90.02}_{\pm0.25}$ 
        & $\underline{91.80}_{\pm0.00}$ 
        & ${90.02}_{\pm0.25}$ 
        & ${90.02}_{\pm0.25}$        
        & ${91.15}_{\pm0.15}$
        & $\boldsymbol{92.75}_{\pm0.15}$ \\

        &GRAPE
        & ${92.60}_{\pm0.02}$ 
        & ${91.36}_{\pm0.01}$ 
        & ${92.23}_{\pm0.09}$ 
        & ${92.21}_{\pm0.01}$ 
        & ${91.50}_{\pm0.02}$
        & $\underline{92.32}_{\pm0.04}$
        & $\boldsymbol{92.39}_{\pm0.01}$ \\

        &ProGCL
        & ${93.04}_{\pm0.01}$ 
        & ${92.05}_{\pm0.02}$ 
        & ${90.52}_{\pm0.01}$ 
        & ${91.97}_{\pm0.01}$ 
        & ${91.97}_{\pm0.01}$
        & $\underline{92.62}_{\pm0.00}$
        & $\boldsymbol{92.96}_{\pm0.00}$ \\

        &HomoGCL
        & ${93.35}_{\pm0.01}$ 
        & $\underline{93.00}_{\pm0.02}$ 
        & ${92.37}_{\pm0.01}$ 
        & ${92.60}_{\pm0.05}$ 
        & ${92.53}_{\pm0.16}$
        & ${92.52}_{\pm0.03}$
        & $\boldsymbol{93.10}_{\pm0.31}$ \\

        &GRACE+
        & ${92.55}_{\pm0.01}$ 
        & ${91.39}_{\pm0.01}$ 
        & ${91.52}_{\pm0.01}$ 
        & $\underline{91.64}_{\pm0.01}$ 
        & ${91.49}_{\pm0.02}$
        & ${91.01}_{\pm0.08}$
        & $\boldsymbol{91.73}_{\pm0.02}$ \\

        &ReGCL
        & ${93.27}_{\pm0.03}$ 
        & ${92.30}_{\pm0.01}$ 
        & ${92.33}_{\pm0.01}$ 
        & ${92.33}_{\pm0.01}$ 
        & ${92.39}_{\pm0.05}$
        & $\underline{92.54}_{\pm0.02}$
        & $\boldsymbol{93.03}_{\pm0.07}$\\

        &GRACE-IS
        & ${93.14}_{\pm0.00}$ 
        & ${89.45}_{\pm0.03}$ 
        & $\underline{92.46}_{\pm0.12}$ 
        & ${91.42}_{\pm0.02}$ 
        & ${90.18}_{\pm0.03}$
        & ${92.09}_{\pm0.02}$
        & $\boldsymbol{92.86}_{\pm0.01}$ \\
		&E2Neg
        & ${93.36}_{\pm0.76}$
        & ${92.29}_{\pm0.05}$
        & $\boldsymbol{93.13}_{\pm0.18}$
        & ${92.44}_{\pm0.16}$
        & ${92.92}_{\pm0.22}$
        & ${93.02}_{\pm0.07}$
        & $\underline{93.06}_{\pm0.00}$\\
        &SPGCL
        & ${94.83}_{\pm0.05}$
        & ${91.50}_{\pm0.07}$
        & ${91.77}_{\pm0.06}$
        & ${91.68}_{\pm0.12}$
        & ${91.65}_{\pm0.13}$
        & $\underline{92.44}_{\pm0.20}$
        & $\boldsymbol{92.46}_{\pm0.28}$\\
        &CaliGCL
        & ${93.72}_{\pm0.24}$
        & ${90.68}_{\pm0.04}$
        & ${91.19}_{\pm0.16}$
        & $\underline{91.68}_{\pm0.04}$
        & $\underline{91.68}_{\pm0.09}$
        & ${90.77}_{\pm0.03}$
        & $\boldsymbol{91.80}_{\pm0.05}$\\
        
        \bottomrule
    \end{tabular}
    }
    
%    \vspace{2pt}
%	\parbox{0.85\textwidth}{
%    \footnotesize
%    * Oracle results are provided for an upper-bound reference only and are excluded from ranking, ``--'' denotes out of memory (OOM).
%	}
    
    \label{tab:node_cls_1}
    \vspace{-3mm}
\end{table}

\textbf{Datasets and methods.}
{We evaluate {\method} on six benchmark datasets: Cora, CiteSeer, PubMed \citep{yang2016revisiting}, Am-Photo, Am-Computer \citep{shchur2018pitfalls}, and Wiki-CS \citep{mernyei2020wiki}.
We compare {\method} with three unsupervised representation selection methods: {$\alpha$-ReQ} \citep{agrawal2022alpha}, {RankMe} \citep{garrido2023a}, and {LiDAR} \citep{thilak2024lidar}, and one GCL regularizer {Contrast-Reg} \citep{kaili2023calibrating}.
We integrate these methods and {\method} into 12 representative InfoNCE-based GCL variants: {GRACE} \citep{zhu2020deep}, {GCA} \citep{zhu2021Graph}, {ProGCL} \citep{xia2022progcl}, {HomoGCL} \citep{li2023homogcl}, {PiGCL} \citep{he2024new}, {ReGCL} \citep{ji2024regcl}, {GRACE+} \citep{chi2024enhancing}, {GRAPE} \citep{hao2024towards}, {GRACE-IS} \citep{liu2024perfect}, E2Neg \citep{huang2025does}, and CaliGCL \citep{lin2025caligcl}, SPGCL \citep{shan2026revisiting}.\fulljustify}

\textbf{Evaluation protocol.}
{For each backbone--dataset pair, the standard backbone and its variants share the same hyperparameter configuration and are trained for 10,000 epochs, with their final checkpoints (or selected checkpoints) used for evaluation.
We follow the standard public splits for Cora, CiteSeer, and PubMed (20 training nodes per class, 500 validation nodes, and 1,000 test nodes), and random 10\%/10\%/80\% splits for Am-Photo, Am-Computer, and Wiki-CS following \citet{zhu2021Graph}.
Unless otherwise specified, we evaluate frozen embeddings using logistic regression and report the mean test accuracy and standard deviation over 10 random seeds.
We also report \textbf{Oracle} accuracy (best downstream test accuracy) and \textbf{Final} accuracy (at the end of standard training) to assess overfitting. For efficiency, \textbf{Oracle} is evaluated every epoch for the first 200 epochs and every 50 epochs thereafter.
Detailed experimental settings and evaluation protocols can be found in \cref{app-sec:exp_detail}.
The 10,000-epoch protocol tests representation preservation under prolonged optimization rather than prescribing a practical training duration. Oracle serves as a retrospective, label-dependent reference.\fulljustify}

\begin{table}[h]
	\vspace{-2mm}
    \centering
    \caption{
    Node classification accuracy on PubMed, Am-Computer and Wiki-CS. \textbf{Best} and \underline{second best} results are highlighted.
    Oracle results served as an optimistic reference excluded from ranking. }
    \vspace{-1mm}
\setlength{\tabcolsep}{0.2cm}
    \resizebox{\textwidth}{!}{
    \begin{tabular}{clcccccc>{\columncolor{gray!10}}c}
        \toprule
        Dataset&
         Method
        & Oracle
        & Final
        & + $\alpha$-ReQ
        & + RankMe
        & + LiDAR
        & + Contrast-Reg
        & + \method \\
        
        \midrule
                % ==================== PubMed ====================
%        \multicolumn{8}{c}{\textbf{PubMed}} \\
%        \midrule
		\multirow{11}{*}{\textbf{PubMed}}&
        GRACE
        & ${80.78}_{\pm0.10}$ 
        & ${62.33}_{\pm0.13}$ 
        & ${62.44}_{\pm0.09}$ 
        & ${61.72}_{\pm0.10}$ 
        & ${62.34}_{\pm0.08}$
        & $\underline{72.46}_{\pm0.11}$
        & $\boldsymbol{78.19}_{\pm0.19}$
         \\

        &GCA
        & ${80.42}_{\pm0.34}$ 
        & ${57.29}_{\pm0.16}$ 
        & ${56.14}_{\pm0.41}$ 
        & ${57.29}_{\pm0.16}$ 
        & ${57.29}_{\pm0.16}$
        & $\underline{65.26}_{\pm0.22}$
        & $\boldsymbol{77.67}_{\pm0.11}$ \\

        &PiGCL
        & ${80.11}_{\pm0.13}$ 
        & $\underline{70.45}_{\pm0.32}$ 
        & $\underline{70.45}_{\pm0.32}$ 
        & ${69.36}_{\pm0.11}$ 
        & ${68.09}_{\pm0.34}$
        & ${69.94}_{\pm0.20}$
        & $\boldsymbol{78.10}_{\pm0.00}$ \\

        &GRAPE
        & ${80.48}_{\pm0.04}$ 
        & ${62.89}_{\pm0.27}$ 
        & ${62.89}_{\pm0.27}$ 
        & ${62.89}_{\pm0.27}$   
        & ${61.90}_{\pm0.92}$
        & $\underline{69.16}_{\pm0.14}$
        & $\boldsymbol{79.71}_{\pm0.11}$ \\

        &ProGCL
        & ${82.85}_{\pm0.11}$ 
        & ${71.09}_{\pm0.05}$ 
        & $\underline{81.47}_{\pm0.15}$ 
        & ${71.41}_{\pm0.25}$ 
        & ${70.96}_{\pm0.20}$
        & ${80.34}_{\pm0.28}$
        & $\boldsymbol{82.13}_{\pm0.08}$ \\

        &HomoGCL
        & ${80.73}_{\pm0.16}$ 
        & ${64.68}_{\pm0.22}$ 
        & ${64.68}_{\pm0.22}$ 
        & ${64.68}_{\pm0.22}$ 
        & ${64.84}_{\pm0.21}$
        & $\underline{74.18}_{\pm0.43}$
        & $\boldsymbol{79.63}_{\pm0.23}$ \\
        &ReGCL
        & ${81.59}_{\pm0.05}$ 
        & ${62.95}_{\pm0.05}$ 
        & ${62.95}_{\pm0.05}$ 
        & ${63.47}_{\pm0.06}$ 
        & ${63.13}_{\pm0.06}$
        & $\underline{66.41}_{\pm0.12}$
        & $\boldsymbol{79.89}_{\pm0.20}$ \\

        &GRACE-IS
        & ${82.15}_{\pm0.17}$ 
        & ${62.95}_{\pm0.17}$ 
        & ${62.95}_{\pm0.17}$ 
        & ${62.95}_{\pm0.17}$ 
        & ${63.72}_{\pm0.40}$
        & $\underline{67.48}_{\pm0.13}$
        & $\boldsymbol{81.17}_{\pm0.05}$ 
        \\
		&E2Neg
        & ${79.80}_{\pm0.09}$
        & ${69.54}_{\pm0.05}$ 
        & ${64.96}_{\pm0.40}$ 
        & ${65.05}_{\pm0.36}$ 
        & ${70.76}_{\pm0.15}$
        & $\boldsymbol{79.45}_{\pm0.08}$
        & $\underline{77.70}_{\pm0.15}$\\
        &SPGCL
        & ${80.98}_{\pm0.06}$
        & ${71.62}_{\pm0.67}$ 
        & ${70.39}_{\pm0.52}$ 
        & ${70.25}_{\pm0.43}$ 
        & ${70.19}_{\pm0.39}$
        & $\underline{78.55}_{\pm0.07}$
        & $\boldsymbol{78.90}_{\pm0.00}$\\
        &CaliGCL
        & ${81.06}_{\pm0.08}$
        & ${74.05}_{\pm0.19}$ 
        & ${71.41}_{\pm0.78}$ 
        & ${73.84}_{\pm0.51}$ 
        & ${73.29}_{\pm0.48}$
        & $\underline{78.99}_{\pm0.12}$
        & $\boldsymbol{81.40}_{\pm0.00}$\\
        \midrule

%        \multicolumn{8}{c}{\textbf{Am-Computer}} \\
%        \midrule
		\multirow{11}{*}{\textbf{Am-Computer}}&

        GRACE
        & ${88.64}_{\pm0.06}$ 
        & $\underline{87.43}_{\pm0.03}$ 
        & ${84.03}_{\pm0.04}$ 
        & ${86.92}_{\pm0.03}$ 
        & ${87.37}_{\pm0.13}$
        & ${81.66}_{\pm0.58}$
        & $\boldsymbol{88.07}_{\pm0.01}$ \\

        &GCA
        & ${88.59}_{\pm0.01}$ 
        & ${85.96}_{\pm0.03}$ 
        & ${84.90}_{\pm0.01}$ 
        & ${86.94}_{\pm0.03}$ 
        & ${87.27}_{\pm0.01}$
        & $\underline{88.40}_{\pm0.01}$
        & $\boldsymbol{88.44}_{\pm0.00}$ \\

        &PiGCL
        & ${88.55}_{\pm0.03}$ 
        & ${88.12}_{\pm0.02}$ 
        & ${83.93}_{\pm0.04}$ 
        & $\boldsymbol{88.45}_{\pm0.02}$ 
        & ${88.27}_{\pm0.01}$
        & ${86.98}_{\pm0.01}$
        & $\underline{88.40}_{\pm0.02}$ \\

        &GRAPE
        & ${88.18}_{\pm0.01}$ 
        & ${87.26}_{\pm0.01}$ 
        & ${83.63}_{\pm0.06}$ 
        & $\underline{87.69}_{\pm0.01}$ 
        & $\boldsymbol{87.76}_{\pm0.00}$
        & ${87.64}_{\pm0.01}$
        & ${87.53}_{\pm0.06}$ \\

        &ProGCL
        & ${88.91}_{\pm0.04}$ 
        & ${88.18}_{\pm0.01}$ 
        & ${83.33}_{\pm0.15}$ 
        & $\underline{88.47}_{\pm0.01}$ 
        & ${88.43}_{\pm0.04}$
        & ${87.57}_{\pm0.01}$
        & $\boldsymbol{88.75}_{\pm0.01}$ \\

        &HomoGCL
        & ${88.54}_{\pm0.02}$ 
        & ${87.14}_{\pm0.21}$ 
        & ${84.00}_{\pm0.02}$ 
        & ${86.60}_{\pm0.01}$ 
        & ${87.11}_{\pm0.12}$
        & $\underline{87.74}_{\pm0.11}$
        & $\boldsymbol{87.93}_{\pm0.00}$ \\

        &ReGCL
        & ${88.02}_{\pm0.01}$ 
        & ${83.50}_{\pm0.04}$ 
        & ${86.70}_{\pm0.01}$ 
        & $\underline{87.39}_{\pm0.04}$ 
        & ${86.85}_{\pm0.00}$
        & ${86.89}_{\pm0.10}$ 
        & $\boldsymbol{87.90}_{\pm0.01}$ 
        \\

        &GRACE-IS
        & ${88.47}_{\pm0.02}$ 
        & ${88.12}_{\pm0.06}$ 
        & ${84.17}_{\pm0.01}$ 
        & $\boldsymbol{88.31}_{\pm0.02}$ 
        & ${87.94}_{\pm0.02}$
        & ${87.69}_{\pm0.01}$
        & $\underline{88.21}_{\pm0.01}$ \\
		&E2Neg
        & ${88.72}_{\pm0.96}$
        & ${87.13}_{\pm0.00}$
        & $\boldsymbol{88.65}_{\pm0.50}$
        & ${87.41}_{\pm0.51}$
        & ${87.36}_{\pm0.68}$
        & ${87.63}_{\pm0.81}$
        & $\underline{88.25}_{\pm0.00}$\\
        &SPGCL
        & ${90.81}_{\pm0.08}$
        & ${83.19}_{\pm0.06}$
        & ${87.83}_{\pm0.02}$
        & ${88.90}_{\pm0.05}$
        & $\underline{89.59}_{\pm0.05}$
        & ${85.49}_{\pm0.06}$
        & $\boldsymbol{89.64}_{\pm0.08}$\\
        &CaliGCL
        & ${90.79}_{\pm0.28}$
        & ${87.48}_{\pm0.01}$
        & ${87.60}_{\pm0.18}$
        & ${87.67}_{\pm0.03}$
        & ${87.91}_{\pm0.13}$
        & $\boldsymbol{89.38}_{\pm0.26}$
        & $\underline{88.83}_{\pm0.03}$\\        
		\midrule
		\multirow{11}{*}{\textbf{Wiki-CS}}&

        GRACE
        & ${79.64}_{\pm0.04}$ 
        & ${78.84}_{\pm0.10}$ 
        & ${78.87}_{\pm0.13}$ 
        & ${78.93}_{\pm0.23}$ 
        & ${78.79}_{\pm0.08}$
        & $\underline{79.47}_{\pm0.22}$
        & $\boldsymbol{79.57}_{\pm0.30}$ \\

        &GCA
        & ${79.77}_{\pm0.04}$ 
        & ${77.84}_{\pm0.39}$ 
        & ${78.45}_{\pm0.09}$ 
        & ${78.17}_{\pm0.17}$ 
        & ${78.14}_{\pm0.07}$
        & $\boldsymbol{79.35}_{\pm0.05}$
        & $\underline{78.98}_{\pm0.01}$ \\

        &PiGCL
        & ${80.12}_{\pm0.19}$ 
        & ${78.93}_{\pm0.28}$ 
        & ${79.09}_{\pm0.15}$ 
        & $\underline{79.15}_{\pm0.11}$ 
        & ${78.74}_{\pm0.31}$
        & ${77.79}_{\pm0.10}$
        & $\boldsymbol{79.65}_{\pm0.05}$ \\

        &GRAPE
        & ${80.40}_{\pm0.03}$ 
        & $\underline{78.99}_{\pm0.13}$ 
        & ${78.93}_{\pm0.06}$ 
        & ${78.79}_{\pm0.04}$ 
        & ${78.96}_{\pm0.07}$
        & $\boldsymbol{79.81}_{\pm0.06}$
        & ${78.91}_{\pm0.02}$ \\

        &ProGCL
        & ${80.90}_{\pm0.18}$ 
        & ${80.02}_{\pm0.11}$ 
        & $\underline{80.56}_{\pm0.18}$ 
        & ${80.02}_{\pm0.04}$ 
        & ${79.92}_{\pm0.06}$
        & ${80.41}_{\pm0.11}$
        & $\boldsymbol{80.62}_{\pm0.03}$ \\

        &HomoGCL
        & ${80.66}_{\pm0.04}$ 
        & ${75.13}_{\pm0.89}$ 
        & $\boldsymbol{80.66}_{\pm0.04}$ 
        & ${79.26}_{\pm0.34}$ 
        & ${75.14}_{\pm0.71}$
        & ${79.16}_{\pm0.09}$
        & $\underline{79.58}_{\pm0.07}$ \\

        &ReGCL
        & ${79.87}_{\pm0.06}$ 
        & $\underline{79.49}_{\pm0.04}$ 
        & ${79.42}_{\pm0.05}$ 
        & ${79.43}_{\pm0.04}$ 
        & ${79.35}_{\pm0.03}$
        & ${78.62}_{\pm0.07}$
        & $\boldsymbol{79.60}_{\pm0.03}$ \\

        &GRACE-IS
        & ${80.33}_{\pm0.24}$ 
        & ${79.76}_{\pm0.16}$ 
        & ${79.72}_{\pm0.15}$ 
        & ${79.42}_{\pm0.22}$ 
        & $\underline{79.85}_{\pm0.09}$
        & ${79.28}_{\pm0.07}$
        & $\boldsymbol{79.87}_{\pm0.02}$\\
		&E2Neg
        & ${80.86}_{\pm0.04}$
        & ${78.68}_{\pm0.16}$
        & $\underline{79.29}_{\pm0.01}$
        & ${79.01}_{\pm0.17}$
        & ${79.10}_{\pm0.05}$
        & ${79.07}_{\pm0.04}$
        & $\boldsymbol{79.44}_{\pm0.10}$\\
        &SPGCL
        & ${80.48}_{\pm0.04}$
        & ${78.05}_{\pm0.10}$
        & ${78.53}_{\pm0.03}$
        & ${79.04}_{\pm0.03}$
        & $\boldsymbol{80.03}_{\pm0.06}$
        & ${78.81}_{\pm0.10}$
        & $\underline{79.20}_{\pm0.03}$\\
        &CaliGCL
        & ${80.42}_{\pm0.15}$
        & ${78.61}_{\pm0.10}$
        & ${79.45}_{\pm0.17}$
        & ${79.32}_{\pm0.08}$
        & ${78.61}_{\pm0.10}$
        & $\underline{79.52}_{\pm0.18}$
        & $\boldsymbol{80.08}_{\pm0.03}$\\

        \bottomrule
    \end{tabular}
    }
    
    \vspace{2pt}
	\parbox{1\textwidth}{
    \footnotesize
    * GRACE+ runs out of memory on these datasets and is therefore omitted.
	}
    
    \label{tab:node_cls_2}
    \vspace{-3mm}
\end{table}

\subsection{Main Results}
\textbf{Overfitting mitigation.}
{In \cref{tab:node_cls_1,tab:node_cls_2}, {\method} ranks first among the compared methods in 57 of 69 settings. On Cora, CiteSeer, and PubMed, it ranks first in 33 of 35 settings and outperforms the strongest competing method for each backbone by 5.38, 4.91, and 6.42 percentage points on average, respectively. Its average gains over the unregulated final checkpoints are 14.92, 16.72, and 13.15 percentage points.
In contrast, the average gains over the unregulated final checkpoints are smaller on Am-Photo, Am-Computer, and Wiki-CS, where the average final--oracle gaps are also smaller. This pattern is consistent with our conclusion in \cref{thm:structure_dependence}.
As shown in \cref{tab:node_cls_projector}, the projection head is also insufficient to prevent overfitting, and {\method} is complementary to the projection-head design and can be seamlessly combined with it to further mitigate contrastive overfitting.
We also demonstrate the effectiveness of {\method} on node clustering and link reconstruction tasks in \cref{sec:additional_tasks}.\fulljustify}

\begin{figure}[h]

	% \vspace{-10pt}
	\centering
	\subfloat[Learning rate\label{fig:robustness_lr}]{
		\includegraphics[scale=0.28]{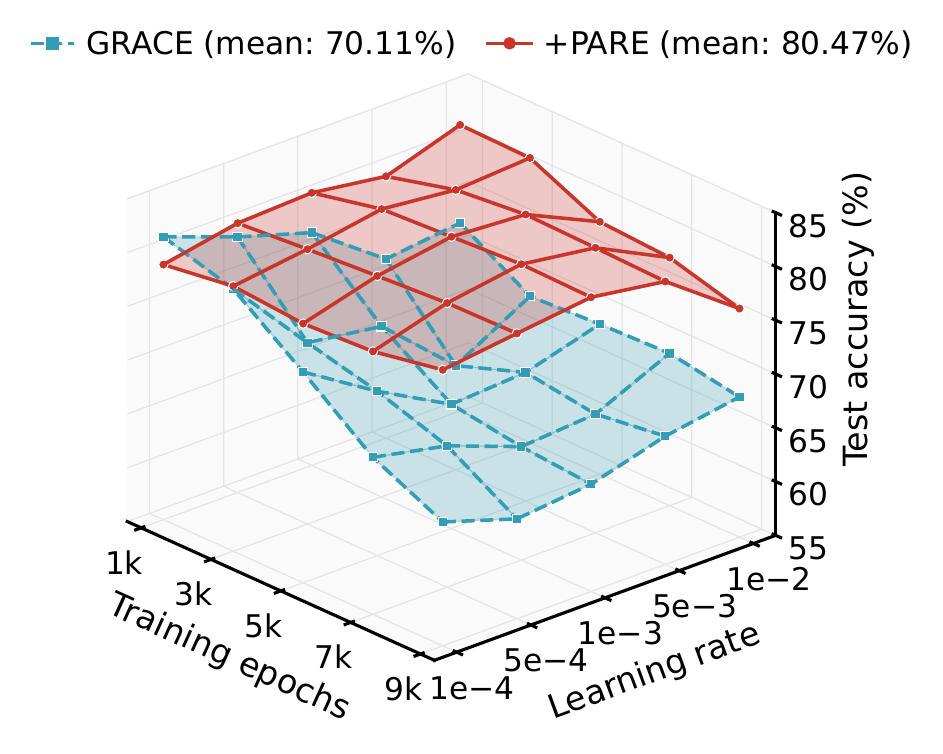}
	}
	\subfloat[Early-stop\label{fig:robustness_patience}]{
		\includegraphics[scale=0.28]{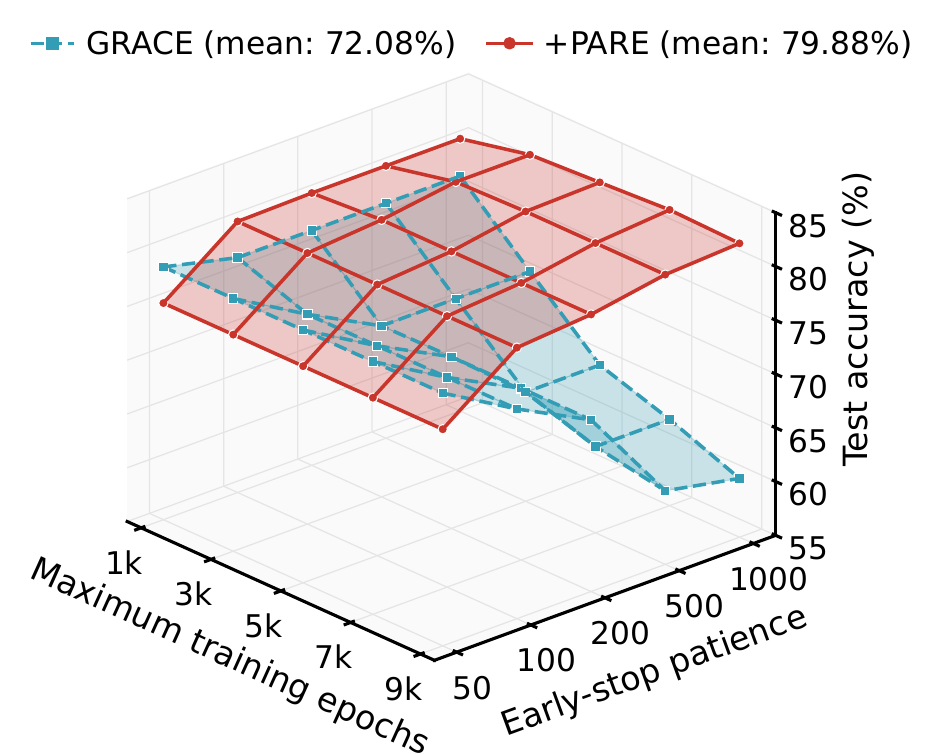}}
	\subfloat[Parameter EMA\label{fig:lr_weight}]{
		\includegraphics[scale=0.28]{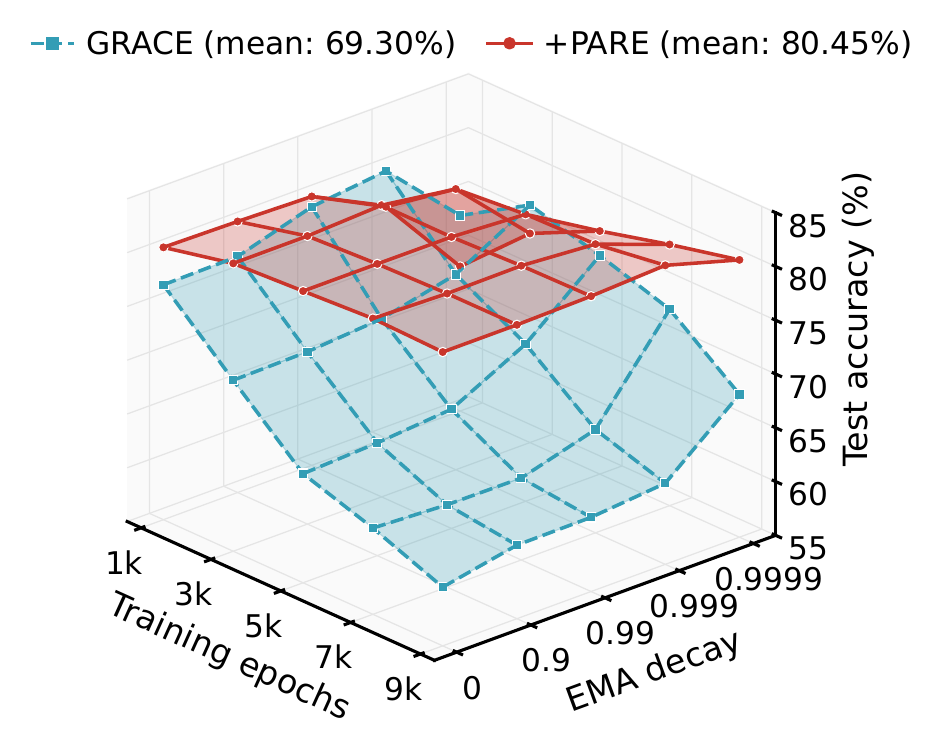}
	}
	% \vspace{-1mm}
	\caption{
		Robustness to training configurations. Each panel compares GRACE's test accuracy with and without {\method}. Accuracies are averaged over the configurations shown in each panel.
	}
	\label{fig:robustness}
	\vspace{-10pt}
\end{figure}
\textbf{Robustness to training configurations.}
{We vary the training horizon jointly with the base learning rate, early-stopping patience, or parameter EMA decay, using 5 random seeds per configuration to limit computational costs. As shown in \cref{fig:robustness}, standard GRACE suffers substantial performance degradation under many configurations, whereas {\method} consistently improves mean accuracy across the three grids from 70.11\% to 80.47\%, 72.08\% to 79.88\%, and 69.30\% to 80.45\%, respectively. These results suggest that {\method} reduces hyperparameter sensitivity and complements early stopping and parameter averaging, particularly when downstream labels are unavailable for configuration selection. Similar results with cosine decay, ReduceLROnPlateau, and warmup followed by cosine decay are reported in \cref{sec:extended_robustness}.\fulljustify}
\begin{wrapfigure}{r}{0.55\textwidth}
	\vspace{-18pt}
	\centering
	\subfloat[Loss-accuracy trajectory]{\includegraphics[width=0.47\linewidth]{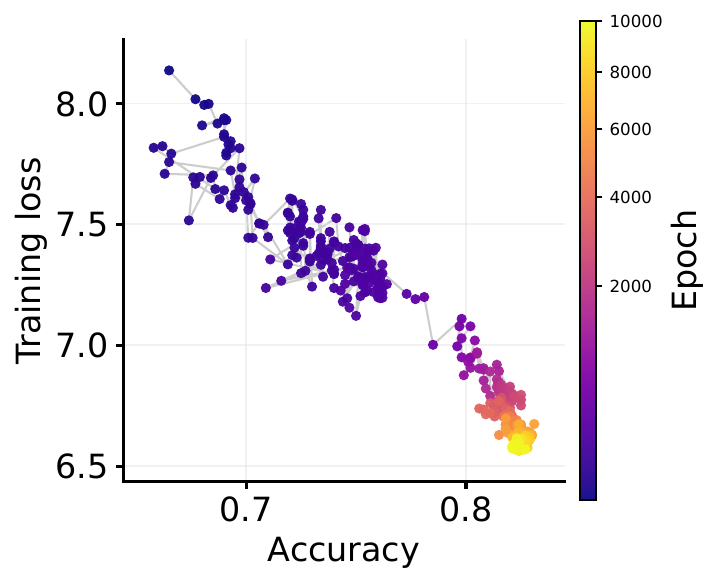}}
	\subfloat[Training dynamics]{\includegraphics[width=0.49\linewidth]{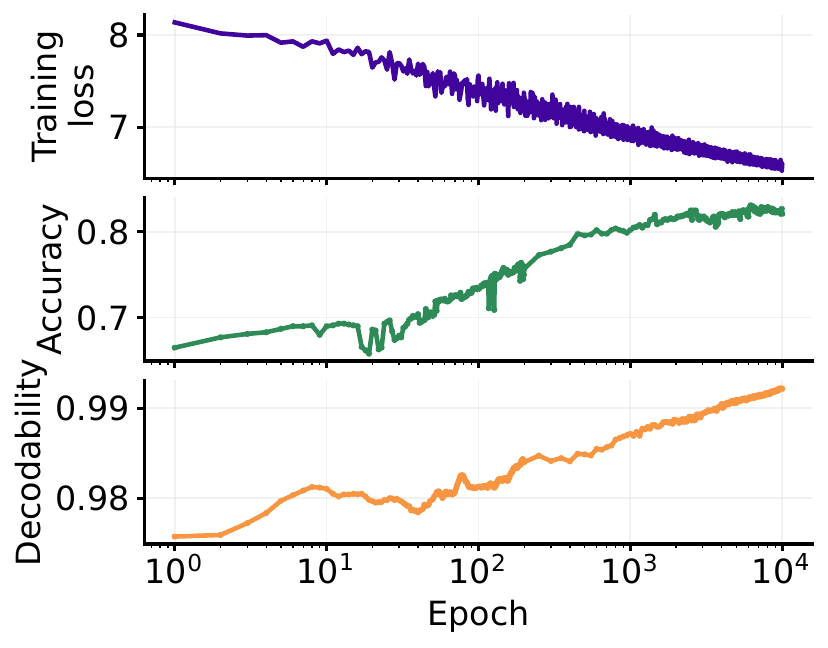}}
	\vspace{-1mm}
	\caption{Training process of {\method}.}
	\label{fig:training_trajectory}
	\vspace{-20pt}
\end{wrapfigure}

\textbf{Behavior analysis.}
{\cref{fig:training_trajectory} shows the optimization process of GRACE equipped with {\method} on Cora.
Compared with standard GRACE in \cref{fig:overfitting}, the pronounced late-stage decline in downstream accuracy is largely suppressed, even as the contrastive loss continues to decrease. Structural decodability and downstream accuracy also exhibit aligned temporal trajectories: both improve during early training and remain high in the later stage.\fulljustify}

\begin{wrapfigure}{r}{0.33\textwidth}
	\vspace{-10pt}
	\centering
	\includegraphics[width=\linewidth]{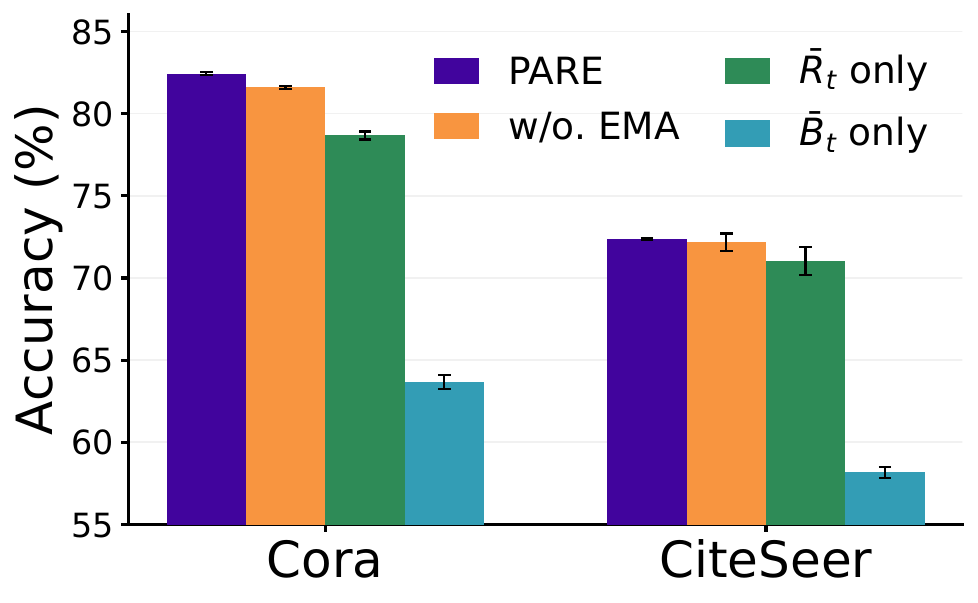}
	\caption{Component ablation.}
	\label{fig:ablation}
	%	\vspace{-10pt}
\end{wrapfigure}
\textbf{Component ablation.}
{As shown in \cref{fig:ablation}, the complete {\method} formulation achieves the highest accuracy on both Cora and CiteSeer. Removing EMA causes a relatively small performance decrease, supporting the usefulness of temporal smoothing for estimating local optimization progress. Using only the marginal-return term $\bar R_t$ (\cref{eq:r_t}) results in a larger decrease, whereas using only the contrastive-gain term $\bar B_t$ (\cref{eq:ema_progress}) produces the largest degradation.
These results suggest that the two components capture complementary signals and that their combination is essential for achieving better performance.\fulljustify}

\section{Conclusion}

In this paper, we investigate \emph{contrastive overfitting} in graph contrastive learning, where continued optimization of the contrastive objective degrades downstream performance despite a decreasing training loss. We show that this phenomenon is closely related to the topology-agnostic nature of instance-level contrastive objectives. While graph encoders initially exploit graph structure, excessive contrastive optimization can gradually drive representations toward a topology-independent geometry and weaken useful structural information. Our theoretical analysis characterizes this topology-independent optimum and explains why such degradation is particularly harmful to structure-dependent downstream tasks. We further identify a low-marginal-return regime, where continued representation drift yields little additional contrastive improvement. {Based on this findings, we propose {\method}, a simple yet effective method that dynamically adjusts contrastive optimization according to training progress, providing a general and architecture-agnostic mechanism for mitigating contrastive overfitting and enhancing the robustness of existing GCLs to hyperparameters.\fulljustify}

\newpage

\section*{Acknowledgments}
{We thank the anonymous reviewers and the area chair for their insightful feedback, which helped us improve the presentation, refine the technical details, and bring our key contributions into sharper focus.
This work was supported by the Japan Society for the Promotion of Science (JSPS) KAKENHI under Grant No. 26K14995 and by JST BOOST, Japan, under Grant No. JPMJBS2424.\fulljustify}

\section*{AI use statement}
{We used ChatGPT to improve the grammar, clarity, and readability of the manuscript and to identify potential logical inconsistencies and reasoning errors in our drafts. We also used ChatGPT to assist in developing and refining code for visualizing experimental results in this paper. All AI-assisted edits were reviewed by the authors, who take full responsibility for the final manuscript.\fulljustify}

\section*{Reproducibility Statement}
To facilitate experiment reproducibility, we provide our source code,
experimental configurations, and instructions for reproducing
the main results at \url{https://github.com/chengpei-wu/PARE}.

\bibliographystyle{iclr2027_conference}
\bibliography{refs.bib}

\newpage
\appendix
\appendixsetup

\part{Appendix}
\parttoc

\newpage

\section{Related Work}\label{sec:related_works}
\subsection{Graph Contrastive Learning}
Graph contrastive learning (GCL) has become a prominent paradigm for self-supervised graph representation learning, aiming to learn informative representations without relying on task-specific labels \citep{ju2024towards}. In general, existing GCL methods differ mainly in how they construct graph views, define contrastive pairs, and formulate the optimization objective. For node-level representation learning, contrast can be performed either across different representation scales or directly between node representations. Early representative methods mainly adopt local--global contrast. For example, Deep Graph Infomax (DGI) \citep{velivckovic2019deep} maximizes the mutual information between node representations and a global graph summary, while MVGRL \citep{hassani2020contrastive} extends this idea by constructing multiple structural views based on the original graph and graph diffusion and contrasting node- and graph-level representations across views. These methods established mutual-information maximization as an important principle for self-supervised node representation learning.

A major line of subsequent node-level GCL methods adopts local-level contrast, where different augmented views of the same graph are encoded by a shared GNN and node representations are directly contrasted across views. Among them, GRACE \citep{zhu2020deep} is a representative framework based on the InfoNCE objective \citep{oord2018representation}. GRACE generates two graph views through random edge dropping and feature masking, treats representations of the same node across the two views as a positive pair, and regards representations of other nodes as negatives. This instance-discrimination formulation has subsequently become a widely adopted paradigm for node-level GCL. Building upon this framework, GCA \citep{zhu2021Graph} introduces adaptive graph augmentations that assign different perturbation probabilities to edges and feature dimensions according to their importance. Subsequent studies further extend InfoNCE-based GCL from different perspectives. For example, Localized GCL \citep{zhang2022localized} constructs positive pairs from local neighborhoods and introduces a kernelized contrastive objective, while ProGCL \citep{xia2022progcl} improves negative sampling by explicitly accounting for false negatives. Collectively, these methods refine graph augmentation, contrastive pair construction, and sampling strategies to better accommodate the relational characteristics of graph data.

Beyond negative-sample-based contrastive objectives, negative-free approaches have also been explored for node-level graph representation learning. BGRL \citep{thakoor2022largescale}, for example, adapts the bootstrapping principle of BYOL \citep{grill2020bootstrap} to graphs and learns node representations by matching an online encoder with a slowly updated target encoder across augmented graph views. Similarly, CCA-SSG \citep{zhang2021canonical} shares the redundancy-reduction principle of Barlow Twins \citep{zbontar2021barlow}, while deriving its objective from canonical correlation analysis. Despite these alternative formulations, InfoNCE-based methods remain one of the most widely studied families of node-level GCL and form the primary setting considered in this work.

\subsection{Recent Advances Related to Graph Contrastive Overfitting}
\label{sec:contrastive_overfitting_related}

Several recent studies have identified limitations of InfoNCE-based GCL that are closely related to the \emph{contrastive overfitting} phenomenon studied in this work. One line of research focuses on the construction of positive and negative pairs. ProGCL \citep{xia2022progcl} observes that similarity-based hard-negative mining can preferentially select false negatives due to graph message passing, and estimates the probability of a negative sample being a true negative for more reliable hard-negative mining. HomoGCL \citep{li2023homogcl} exploits graph homophily to expand the positive set with neighboring nodes, while GRAPE \citep{hao2024towards} adopts a subspace-preserving perspective to perform expansive and adaptive hard-negative mining. GRACE+ \citep{chi2024enhancing} further constructs positive and negative sampling distributions according to node similarity to alleviate limited positive sampling and false negatives. E2Neg \citep{huang2025does} shows that incorporating excessive negative samples can impair representation discriminability due to topological coupling among nodes, and proposes a centrality-based sampling strategy to select a small set of representative negatives. CaliGCL \citep{lin2025caligcl} identifies biases in similarity estimation and contrastive pair assignment arising from conflicting feature components and augmentation-induced semantic shifts, respectively, and mitigates them through a partitioned similarity measure and a semantic consistency discriminator. These methods mainly improve the quality of contrastive pairs and the attainable representation quality of GCL.
Another line of work investigates conflicts or discrepancies induced by the contrastive objective itself. PiGCL \citep{he2024new} identifies implicit conflicts between GNN message passing and InfoNCE-based instance discrimination and suppresses conflicting contrastive signals during optimization. ReGCL \citep{ji2024regcl} further studies such conflicts from a gradient perspective and mitigates them through gradient-guided structure learning and a reweighted InfoNCE objective. SPGCL \citep{shan2026revisiting} reveals that GNN message passing can trivialize positive pair alignment, thereby weakening the learning signals provided by positive samples, and introduces a Dirichlet energy-based strategy for selective feature propagation and positive sampling. Closely related studies have also questioned whether improved contrastive optimization necessarily leads to better downstream representations. GRACE-IS \citep{liu2024perfect} shows that excessive alignment of positive pairs can impair generalization, while Contrast-Reg \citep{kaili2023calibrating} identifies discrepancies between contrastive-pair optimization and downstream performance and introduces a regularization strategy to improve their consistency.

Overall, these studies primarily address factors that limit the best achievable representation quality of GCL, rather than the overfitting regime considered here, where continued contrastive optimization after high-quality representations have been learned progressively degrades downstream performance. Moreover, under the converged-training setting considered in this work, experimental results in \cref{sec:exp} show that these methods remain susceptible to contrastive overfitting.

Beyond graph learning, prior studies have examined the discrepancy between contrastive objectives and downstream representation quality: \citet{bao2022surrogate} theoretically characterize the surrogate gap between contrastive and supervised losses, while \citet{rabin2024overfitting} investigate overfitting in conventional contrastive learning.
Our work is also related to unsupervised model and representation selection, where the goal is to assess representation quality without access to downstream labels. \citet{locatello2019challenging} highlight the difficulty of unsupervised model selection in disentangled representation learning, while ModelCentrality \citep{lin2020infogan} addresses this challenge through inter-model agreement. SelfAugment \citep{reed2021selfaugment} exploits a self-supervised rotation prediction task as a proxy for representation quality to guide augmentation policy selection. $\alpha$-ReQ \citep{agrawal2022alpha} characterizes representation quality through the power-law behavior of the feature covariance eigenspectrum, while RankMe \citep{garrido2023a} employs the effective rank of learned representations as an unsupervised selection criterion. LiDAR \citep{thilak2024lidar} further evaluates representations through the effective rank of the discriminative structure induced by a surrogate self-supervised task. These studies advance label-free representation evaluation and model selection, but do not directly investigate the mechanisms underlying progressive representation degradation during continued GCL optimization. To the best of our knowledge, contrastive overfitting has not been explicitly studied in graph contrastive learning, particularly from the perspective of progressive structural information degradation under continued contrastive optimization.

\section{Additional Experiments}\label{sec:add_exp}

\subsection{Additional Robustness Analysis under Learning-Rate Schedules}
\label{sec:extended_robustness}

\begin{figure}[h]

	\vspace{-13pt}
	\centering
	\subfloat[Cosine decay]{
		\includegraphics[scale=0.28]{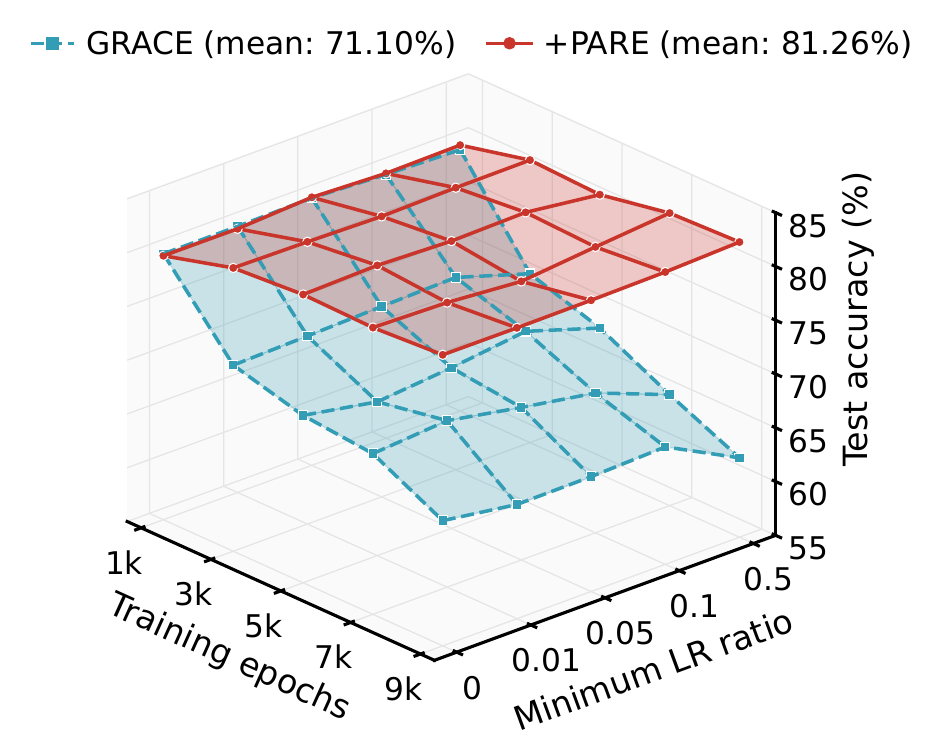}
	}
	\subfloat[ReduceLROnPlateau]{
		\includegraphics[scale=0.28]{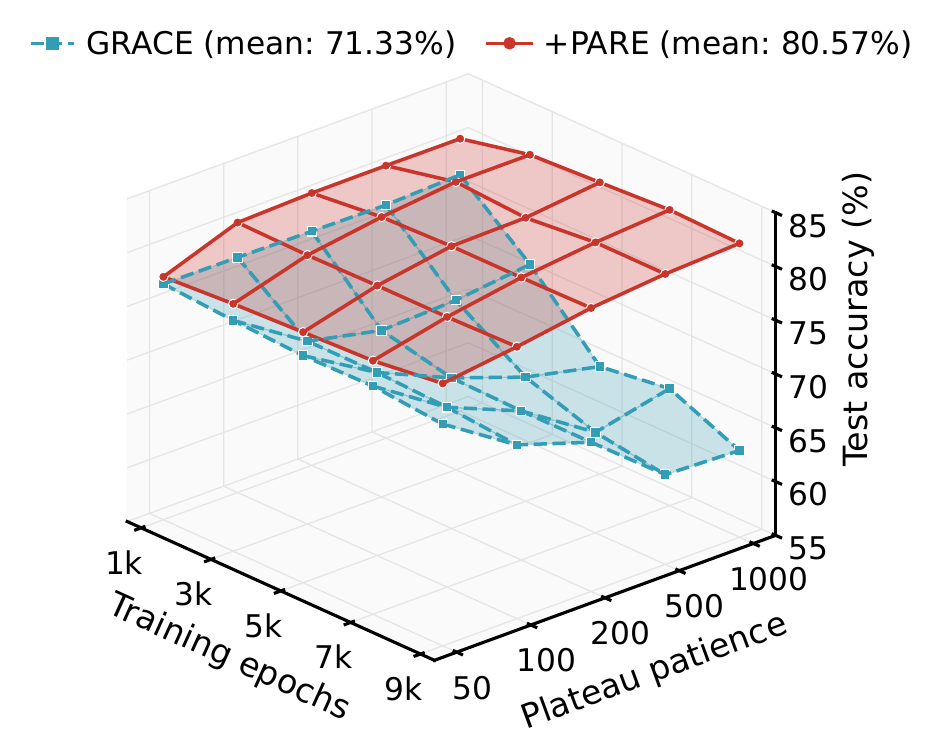}}
	\subfloat[Warmup cosine decay]{
		\includegraphics[scale=0.28]{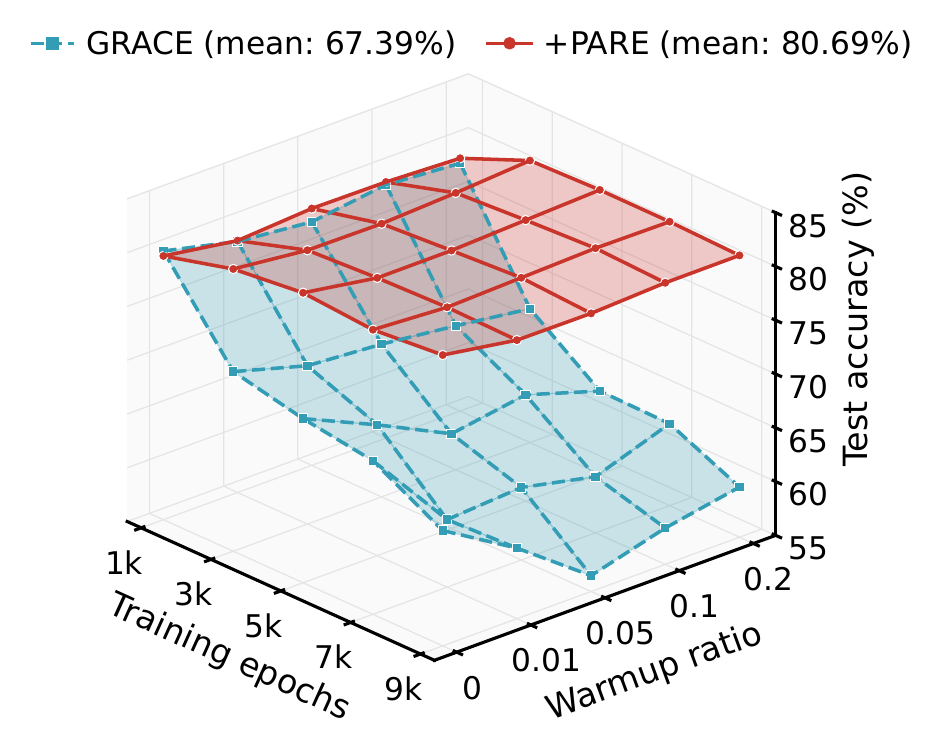}
	}
	\vspace{-1mm}
	\caption{
		Robustness to learning-rate scheduling configurations on Cora. Test accuracy of GRACE with and without {\method} across training horizons and (a) minimum learning-rate ratios under cosine decay, (b) patience values for ReduceLROnPlateau, and (c) warmup ratios under warmup followed by cosine decay. Both variants use the same scheduling configuration at each grid point. Legend values report the mean accuracy over the configurations shown in each panel.
	}
	\label{fig:robustness_schedules}
	\vspace{-13pt}
\end{figure}

We extend the robustness analysis in \cref{fig:robustness} to three learning-rate scheduling strategies on Cora: cosine decay, ReduceLROnPlateau, and warmup followed by cosine decay. For each strategy, we compare GRACE with and without {\method} while jointly varying the training horizon and a scheduling parameter. Specifically, we vary the minimum learning-rate ratio for cosine decay, the patience for ReduceLROnPlateau, and the warmup ratio for warmup followed by cosine decay. Each experiment evaluates a grid of five training horizons and five parameter values, as shown in \cref{fig:robustness_schedules}.

Although these schedules can alleviate degradation under some configurations, their effectiveness remains sensitive to the training horizon and scheduling parameter. Combining them with {\method} generally maintains stronger performance across the tested grids, particularly under extended training.
The mean accuracy increases from 71.10\% to 81.26\% with cosine decay, from 71.33\% to 80.57\% with ReduceLROnPlateau, and from 67.39\% to 80.69\% with warmup followed by cosine decay. These results support the compatibility of {\method} with different learning-rate schedules and its ability to reduce dependence on their configuration.

It is worth noting that the compared methods require predefined scheduling parameters, which are difficult to determine in unsupervised training setting. In contrast, {\method} introduces no additional parameters and demonstrates strong adaptability across different hyperparameter configurations.

\subsection{Impact of Projection Head}
\label{sec:pro_head}

Recent contrastive learning methods often append a projection head after the encoder to decouple the representation space used for downstream tasks from the space in which the contrastive objective is optimized \citep{chen2020simple}. After training, the projection head is discarded, and the encoder output is directly used as the final representation.
Since our theoretical analysis and experiments are built upon the general InfoNCE objective, we further conduct experiments to investigate the impact of the projection head on GCL. As shown in \cref{tab:node_cls_projector}, we additionally report results on the Cora and CiteSeer datasets, with a projection head added to each GCL method. We observe that GCL methods still exhibit varying degrees of overfitting after introducing a projection head, although the degradation is generally less severe than that reported in \cref{tab:node_cls_1}.
This suggests that, although the projection head can alleviate contrastive overfitting to some extent, it cannot fully prevent the degradation of encoder representations under excessive optimization; meanwhile, {\method} is complementary to the projection-head design and can be seamlessly combined with it to further mitigate such degradation.

\begin{table}[ht]
    \centering
    \caption{
    Node classification accuracy (\%) of GCL methods with projection heads.
    }
    \resizebox{0.9\textwidth}{!}{
    \begin{tabular}{lccccccc}
        \toprule
        Method
        & Oracle$^\dagger$
        & Final
        & + $\alpha$-ReQ
        & + RankMe
        & + LiDAR
        & + Contrast-Reg
        & + \method \\
        \midrule

        % ==================== Cora ====================
        \multicolumn{8}{c}{\textbf{Cora}} \\
        \midrule

        GRACE
        & ${82.21}_{\pm0.05}$ 
        & ${61.43}_{\pm0.09}$ 
        & $\underline{77.39}_{\pm0.44}$ 
        & ${64.91}_{\pm0.10}$ 
        & ${70.10}_{\pm0.10}$        
        & ${66.52}_{\pm0.89}$
        & $\boldsymbol{79.94}_{\pm0.23}$ \\

        GCA
        & ${80.44}_{\pm0.46}$ 
        & ${69.57}_{\pm0.46}$ 
        & ${69.23}_{\pm0.45}$ 
        & ${70.55}_{\pm0.42}$ 
        & $\underline{74.04}_{\pm0.50}$
        & ${70.32}_{\pm0.32}$
        & $\boldsymbol{79.70}_{\pm0.12}$ \\

        PiGCL
        & ${81.59}_{\pm0.11}$ 
        & ${72.43}_{\pm0.16}$ 
        & ${77.52}_{\pm0.12}$ 
        & $\underline{79.67}_{\pm0.16}$ 
        & ${73.09}_{\pm0.16}$
        & ${77.21}_{\pm0.27}$
        & $\boldsymbol{80.98}_{\pm0.10}$ \\

        GRAPE
        & ${83.41}_{\pm0.26}$ 
        & ${74.79}_{\pm0.30}$
        & $\underline{79.55}_{\pm0.24}$ 
        & ${76.35}_{\pm0.47}$ 
        & $\underline{79.55}_{\pm0.24}$
        & ${77.47}_{\pm0.06}$
        & $\boldsymbol{82.37}_{\pm0.22}$  \\

        ProGCL
        & ${82.05}_{\pm0.15}$ 
        & ${70.55}_{\pm0.57}$ 
        & ${72.93}_{\pm0.14}$ 
        & ${73.26}_{\pm0.07}$ 
        & $\underline{74.93}_{\pm0.05}$
        & ${70.29}_{\pm0.03}$
        & $\boldsymbol{78.33}_{\pm0.26}$ \\

        HomoGCL
        & ${80.24}_{\pm0.43}$ 
        & ${68.74}_{\pm0.33}$ 
        & $\underline{78.71}_{\pm0.05}$ 
        & ${73.92}_{\pm0.17}$ 
        & ${69.25}_{\pm0.30}$
        & ${71.74}_{\pm0.56}$
        & $\boldsymbol{79.38}_{\pm0.19}$ \\

        GRACE+
        & ${82.73}_{\pm0.28}$ 
        & ${79.32}_{\pm0.15}$ 
        & $\underline{79.76}_{\pm0.43}$ 
        & ${79.25}_{\pm0.19}$ 
        & ${79.55}_{\pm0.17}$
        & ${78.65}_{\pm0.25}$
        & $\boldsymbol{81.97}_{\pm0.33}$ \\

        ReGCL
        & ${81.86}_{\pm0.31}$ 
        & ${63.52}_{\pm0.55}$ 
        & ${77.10}_{\pm0.59}$ 
        & $\boldsymbol{80.50}_{\pm0.24}$ 
        & ${64.41}_{\pm0.64}$
        & ${76.49}_{\pm0.37}$
        & $\underline{79.24}_{\pm0.32}$ \\

        GRACE-IS
        & ${81.44}_{\pm0.68}$ 
        & ${66.05}_{\pm0.38}$ 
        & ${66.05}_{\pm0.38}$ 
        & ${66.05}_{\pm0.38}$ 
        & ${66.74}_{\pm0.28}$
        & $\underline{73.52}_{\pm0.28}$
        & $\boldsymbol{79.31}_{\pm0.40}$ \\

        \midrule

        % ==================== CiteSeer ====================
        \multicolumn{8}{c}{\textbf{CiteSeer}} \\
        \midrule

        GRACE
        & ${70.39}_{\pm0.23}$ 
        & ${66.15}_{\pm0.62}$ 
        & ${68.10}_{\pm0.33}$ 
        & ${66.15}_{\pm0.62}$ 
        & ${68.10}_{\pm0.33}$
        & $\underline{68.69}_{\pm0.42}$
        & $\boldsymbol{70.22}_{\pm0.97}$ \\

        GCA
        & ${71.71}_{\pm0.25}$ 
        & ${66.88}_{\pm0.72}$ 
        & $\underline{67.25}_{\pm0.79}$ 
        & $\underline{67.25}_{\pm0.79}$ 
        & ${67.10}_{\pm0.84}$
        & ${66.69}_{\pm1.80}$
        & $\boldsymbol{71.42}_{\pm0.75}$ \\

        PiGCL
        & ${71.90}_{\pm0.19}$ 
        & ${63.88}_{\pm0.21}$ 
        & $\underline{70.84}_{\pm0.59}$ 
        & $\underline{70.84}_{\pm0.59}$ 
        & ${64.08}_{\pm0.12}$
        & ${65.26}_{\pm0.24}$
        & $\boldsymbol{71.41}_{\pm0.25}$ \\

        GRAPE
        & ${69.99}_{\pm0.16}$ 
        & ${59.36}_{\pm0.68}$ 
        & $\underline{68.65}_{\pm0.20}$ 
        & ${61.39}_{\pm0.31}$ 
        & $\underline{68.65}_{\pm0.20}$
        & ${65.84}_{\pm0.63}$
        & $\boldsymbol{69.49}_{\pm0.15}$ \\

        ProGCL
        & ${70.74}_{\pm0.28}$ 
        & ${66.42}_{\pm0.76}$ 
        & ${66.54}_{\pm0.63}$ 
        & ${66.54}_{\pm0.63}$ 
        & $\underline{66.91}_{\pm0.58}$
        & ${66.77}_{\pm0.50}$
        & $\boldsymbol{69.82}_{\pm0.39}$ \\

        HomoGCL
        & ${68.51}_{\pm0.50}$ 
        & ${62.49}_{\pm0.40}$ 
        & ${63.88}_{\pm0.15}$ 
        & ${63.88}_{\pm0.15}$ 
        & ${63.88}_{\pm0.15}$
        & $\underline{65.72}_{\pm1.16}$
        & $\boldsymbol{67.71}_{\pm0.27}$ \\

        GRACE+
        & ${72.26}_{\pm0.45}$ 
        & ${70.75}_{\pm0.25}$ 
        & ${71.14}_{\pm0.22}$ 
        & $\underline{71.81}_{\pm0.22}$ 
        & $\underline{71.81}_{\pm0.22}$
        & ${71.13}_{\pm0.68}$
        & $\boldsymbol{71.93}_{\pm0.13}$ \\

        ReGCL
        & ${70.63}_{\pm0.26}$ 
        & ${56.26}_{\pm0.80}$ 
        & ${67.04}_{\pm0.21}$ 
        & ${59.42}_{\pm1.19}$ 
        & $\boldsymbol{70.63}_{\pm0.26}$
        & ${64.80}_{\pm1.01}$
        & $\underline{67.58}_{\pm1.39}$ \\

        GRACE-IS
        & ${69.83}_{\pm0.37}$ 
        & ${51.59}_{\pm0.23}$ 
        & ${51.59}_{\pm0.23}$ 
        & ${53.23}_{\pm0.22}$ 
        & $\underline{61.88}_{\pm0.21}$
        & ${60.02}_{\pm0.90}$
        & $\boldsymbol{68.86}_{\pm0.49}$ \\

        \bottomrule
    \end{tabular}
    }
    
    \vspace{2pt}
	\parbox{0.85\textwidth}{
    \footnotesize
    $^\dagger$ Oracle results are provided for reference only and are excluded from ranking.
	}
    
    \label{tab:node_cls_projector}
\end{table}

{

\subsection{Node Clustering and Link Reconstruction}
\label{sec:additional_tasks}

We further evaluate the learned representations through node clustering and link reconstruction on Cora and CiteSeer. Both tasks use frozen, $\ell_2$-normalized node embeddings. We compare the best checkpoint (Oracle), its final checkpoint (Final), and the final checkpoint obtained with {\method} (+{\method}).
For node clustering, we apply K-means to all node embeddings, with the number of clusters set to the number of ground-truth classes. We use 10 initializations per run and at most 300 iterations, reporting NMI as mean $\pm$ standard deviation over 10 evaluation runs.
For link reconstruction, we treat the graph as undirected, remove duplicate edges and self-loops, and sample an equal number of non-edges as negative pairs. Positive and negative pairs are split into training, validation, and test sets with a 70\%/15\%/15\% ratio, fixed across all methods. We train a bilinear classifier in using binary cross-entropy loss and AdamW with a learning rate of $0.01$ and weight decay of $10^{-4}$. The probe is trained for at most 300 epochs and selected by validation loss. We report ROC-AUC over 10 probe initializations with fixed embeddings and pair splits.
As shown in \cref{tab:node_clustering} and \cref{tab:link_reconstruction}, the original backbones generally exhibit degraded clustering and reconstruction performance at their final checkpoints relative to Oracle. {\method} generally improves final-checkpoint performance on both tasks, indicating that its benefits extend beyond node-classification accuracy.

\begin{table}[ht]

	\centering
	\caption{ Node clustering performance measured by Normalized Mutual Information (NMI) (\%).}
	\label{tab:node_clustering}
	\small
	\setlength{\tabcolsep}{4pt}
	\begin{tabular}{lcccccc}
		\toprule
		         & \multicolumn{3}{c}{Cora} & \multicolumn{3}{c}{CiteSeer}                                                                                                                                         \\
		\cmidrule(lr){2-4}
		\cmidrule(lr){5-7}
		Method   & Oracle                   & Final                        & +PARE                                         & Oracle            & Final             & +PARE                                         \\
		\midrule
		GRACE    & $55.32_{\pm0.08}$        & $24.92_{\pm2.10}$            & \cellcolor{gray!15}$\mathbf{56.00}_{\pm0.95}$ & $42.46_{\pm0.06}$ & $16.47_{\pm1.50}$ & \cellcolor{gray!15}$\mathbf{43.01}_{\pm0.15}$ \\
		GCA      & $49.95_{\pm0.02}$        & $35.39_{\pm1.62}$            & \cellcolor{gray!15}$\mathbf{54.30}_{\pm0.93}$ & $43.94_{\pm0.86}$ & $7.84_{\pm1.61}$  & \cellcolor{gray!15}$\mathbf{42.21}_{\pm0.04}$ \\
		PiGCL    & $53.48_{\pm0.12}$        & $4.15_{\pm0.39}$             & \cellcolor{gray!15}$\mathbf{13.20}_{\pm0.45}$ & $42.60_{\pm0.82}$ & $12.05_{\pm1.39}$ & \cellcolor{gray!15}$\mathbf{40.04}_{\pm0.21}$ \\
		GRAPE    & $57.69_{\pm1.35}$        & $29.78_{\pm2.65}$            & \cellcolor{gray!15}$\mathbf{55.38}_{\pm0.29}$ & $41.91_{\pm0.16}$ & $14.99_{\pm0.91}$ & \cellcolor{gray!15}$\mathbf{41.98}_{\pm0.14}$ \\
		ProGCL   & $55.63_{\pm0.19}$        & $33.47_{\pm1.02}$            & \cellcolor{gray!15}$\mathbf{52.45}_{\pm0.08}$ & $42.46_{\pm0.03}$ & $38.87_{\pm0.00}$ & \cellcolor{gray!15}$\mathbf{40.36}_{\pm0.15}$ \\
		HomoGCL  & $50.81_{\pm1.56}$        & $35.33_{\pm0.77}$            & \cellcolor{gray!15}$\mathbf{58.27}_{\pm1.24}$ & $39.07_{\pm0.44}$ & $20.65_{\pm1.25}$ & \cellcolor{gray!15}$\mathbf{41.70}_{\pm0.05}$ \\
		GRACE+   & $57.55_{\pm0.62}$        & $52.77_{\pm0.03}$            & \cellcolor{gray!15}$\mathbf{57.32}_{\pm0.42}$ & $41.43_{\pm1.99}$ & $42.18_{\pm1.49}$ & \cellcolor{gray!15}$\mathbf{42.30}_{\pm0.04}$ \\
		ReGCL    & $56.72_{\pm0.27}$        & $19.43_{\pm2.33}$            & \cellcolor{gray!15}$\mathbf{55.53}_{\pm0.19}$ & $40.81_{\pm0.82}$ & $13.95_{\pm1.01}$ & \cellcolor{gray!15}$\mathbf{41.82}_{\pm0.03}$ \\
		GRACE-IS & $55.48_{\pm5.01}$        & $31.69_{\pm2.23}$            & \cellcolor{gray!15}$\mathbf{59.77}_{\pm2.28}$ & $40.47_{\pm0.04}$ & $13.74_{\pm1.17}$ & \cellcolor{gray!15}$\mathbf{40.55}_{\pm0.21}$ \\
		\bottomrule
	\end{tabular}
\end{table}

\begin{table}[ht]

	\centering
	\caption{ Link reconstruction performance measured by ROC-AUC (\%). }
	\label{tab:link_reconstruction}
	\small
	\setlength{\tabcolsep}{4pt}
	\begin{tabular}{lcccccc}
		\toprule
		         & \multicolumn{3}{c}{Cora} & \multicolumn{3}{c}{CiteSeer}                                                                                                                                         \\
		\cmidrule(lr){2-4}
		\cmidrule(lr){5-7}
		Method   & Oracle                   & Final                        & +PARE                                         & Oracle            & Final             & +PARE                                         \\
		\midrule
		GRACE    & $98.96_{\pm0.05}$        & $97.91_{\pm0.17}$            & \cellcolor{gray!15}$\mathbf{99.32}_{\pm0.05}$ & $98.89_{\pm0.08}$ & $98.09_{\pm0.24}$ & \cellcolor{gray!15}$\mathbf{98.64}_{\pm0.11}$ \\
		GCA      & $98.61_{\pm0.02}$        & $98.28_{\pm0.15}$            & \cellcolor{gray!15}$\mathbf{99.37}_{\pm0.01}$ & $99.05_{\pm0.08}$ & $97.42_{\pm0.40}$ & \cellcolor{gray!15}$\mathbf{98.86}_{\pm0.07}$ \\
		PiGCL    & $99.29_{\pm0.04}$        & $97.73_{\pm0.28}$            & \cellcolor{gray!15}$\mathbf{99.27}_{\pm0.07}$ & $99.12_{\pm0.08}$ & $98.49_{\pm0.20}$ & \cellcolor{gray!15}$\mathbf{98.87}_{\pm0.07}$ \\
		GRAPE    & $99.19_{\pm0.05}$        & $97.91_{\pm0.15}$            & \cellcolor{gray!15}$\mathbf{99.17}_{\pm0.07}$ & $98.98_{\pm0.08}$ & $98.00_{\pm0.16}$ & \cellcolor{gray!15}$\mathbf{98.61}_{\pm0.11}$ \\
		ProGCL   & $99.13_{\pm0.02}$        & ${98.98}_{\pm0.10}$          & \cellcolor{gray!15}$\mathbf{99.03}_{\pm0.04}$ & $98.73_{\pm0.12}$ & $98.36_{\pm0.06}$ & \cellcolor{gray!15}$\mathbf{99.06}_{\pm0.10}$ \\
		HomoGCL  & $99.01_{\pm0.05}$        & $97.70_{\pm0.14}$            & \cellcolor{gray!15}$\mathbf{99.11}_{\pm0.04}$ & $98.95_{\pm0.07}$ & $98.01_{\pm0.18}$ & \cellcolor{gray!15}$\mathbf{98.72}_{\pm0.11}$ \\
		GRACE+   & $99.23_{\pm0.05}$        & $99.07_{\pm0.09}$            & \cellcolor{gray!15}$\mathbf{99.20}_{\pm0.04}$ & $98.79_{\pm0.07}$ & $98.81_{\pm0.11}$ & \cellcolor{gray!15}$\mathbf{99.23}_{\pm0.09}$ \\
		ReGCL    & $98.66_{\pm0.05}$        & $96.43_{\pm0.17}$            & \cellcolor{gray!15}$\mathbf{99.19}_{\pm0.04}$ & $98.66_{\pm0.07}$ & $95.85_{\pm0.25}$ & \cellcolor{gray!15}$\mathbf{98.61}_{\pm0.11}$ \\
		GRACE-IS & $99.27_{\pm0.04}$        & $97.34_{\pm0.25}$            & \cellcolor{gray!15}$\mathbf{99.48}_{\pm0.04}$ & $99.12_{\pm0.07}$ & $98.45_{\pm0.19}$ & \cellcolor{gray!15}$\mathbf{99.16}_{\pm0.09}$ \\
		\bottomrule
	\end{tabular}
\end{table}
}

\subsection{GCL Methods with Non-InfoNCE Objectives}
\label{sec:exp_noninfo}

Beyond InfoNCE-based GCL methods, as an exploratory supplementary study, we further evaluate three representative GCL models that adopt non-InfoNCE Objectives and training paradigms: DGI \citep{velivckovic2019deep}, CCA-SSG \citep{zhang2021canonical}, and BGRL \citep{thakoor2022largescale}. Their optimization objectives are summarized in \cref{tab:gcls}.

\begin{table}[htbp]
	\centering
	\caption{Different GCL objectives. }
	\resizebox{1\linewidth}{!}{
	
	\begin{threeparttable}
	\begin{tabular}{ccc}
		\toprule
		Method &   contrastive objective  &  contrastive strategy     \\
		\midrule
		GRACE  & $\frac{1}{2N} \sum_{i=1}^{N} \left[ \mathcal{L}(z_i^{1},z_i^{2}) + \mathcal{L}(z_i^{2},z_i^{1}) \right]$ & InfoNCE-based  \\
		
		CCA-SSG$^\ddagger$ & $\left \|  \rmU-\rmV\right \| ^2 + \lambda \left (\left \| \rmU^{\top}\rmU-\rmI \right \|^2+ \left \| \rmV^{\top}\rmV-\rmI \right \|^2 \right)$ & CCA-based  \\
		
		DGI$^\dagger$  & $-\frac{1}{N+M}\left[
\sum_{i=1}^{N}\mathbb{E}_{\mathcal{G}}
\log \mathcal{D}(\mathbf{h}_i,\mathbf{s})
+
\sum_{j=1}^{M}\mathbb{E}_{\tilde{\mathcal{G}}}
\log\left(1-\mathcal{D}(\tilde{\mathbf{h}}_j,\mathbf{s})\right)
\right]$ & InfoMax-based   \\

		BGRL$^*$ & $-\frac{1}{2N}\sum_{i=1}^{N}
\left[
\cos(\mathbf{p}_i^{U},\mathrm{sg}(\mathbf{z}_i^{V}))
+
\cos(\mathbf{p}_i^{V},\mathrm{sg}(\mathbf{z}_i^{U}))
\right]$ & Bootstrap-based \\
		
		\bottomrule
	\end{tabular}%
	\end{threeparttable}
}

\parbox{0.9\textwidth}{
\footnotesize
$^\dagger$ $\tilde{\mathcal{G}}$ is the corrupted graph of $\mathcal{G}$.

$^\ddagger$ $\mathbf{U}$ and $\mathbf{V}$ denote the node embeddings learned from two augmented graph views 
$\mathcal{G}_U$ and $\mathcal{G}_V$, respectively.

$^*$ $\mathbf{p}_i^{U}$ and $\mathbf{p}_i^{V}$ denote the online predictions
of node $i$ from the two graph views, while $\mathbf{z}_i^{U}$ and
$\mathbf{z}_i^{V}$ denote the corresponding target representations.
$\mathrm{sg}(\cdot)$ denotes the stop-gradient operation, and the target
encoder is updated as an exponential moving average of the online encoder.
}

\label{tab:gcls}%
\end{table}%

\begin{figure}[htbp]
	\centering
	\subfloat[Cora]{
		\includegraphics[scale=0.42]{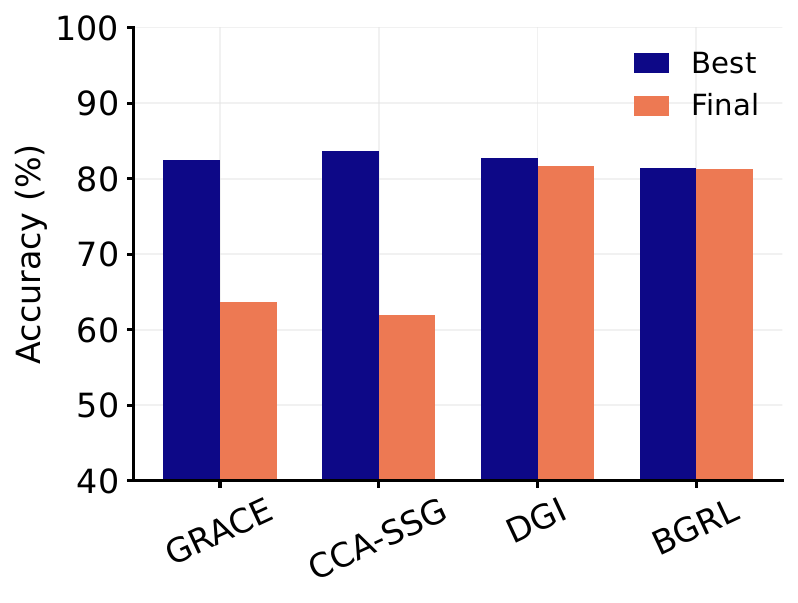}
	}
	\quad\quad
	\subfloat[CiteSeer]{
		\includegraphics[scale=0.42]{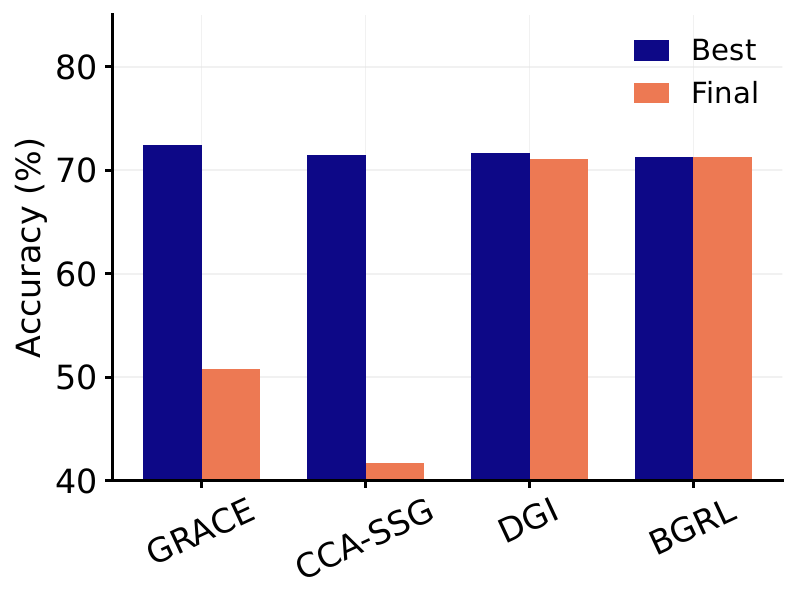}
	}
	\caption{Performance degradation under different self-supervised objectives.}
	\label{fig:performance_gap_cl}
\end{figure}

Interestingly, as shown in \cref{fig:performance_gap_cl}, the behaviors of these non-InfoNCE methods are closely related to their optimization objectives and training paradigms. CCA-SSG, although not based on InfoNCE, still exhibits clear overfitting. Its objective combines cross-view alignment with feature decorrelation, but does not explicitly constrain graph structural information to be preserved during optimization. Therefore, continued optimization may still improve the self-supervised objective at the expense of structure-relevant information, suggesting that contrastive overfitting is not specific to InfoNCE. In contrast, DGI and BGRL show little performance degradation. DGI adopts a local-global discrimination objective rather than instance-level local-local separation, and thus does not continuously push individual nodes apart from one another. BGRL further avoids explicit negative separation and employs a slowly updated target encoder with stop-gradient, which may stabilize the representation trajectory during training.
These results further suggest that contrastive overfitting is closely related to the optimization pressure toward topology-agnostic representations, rather than being an artifact specific to the InfoNCE formulation.

\subsection{Visualizations}
\label{sec:ex_vis}

\begin{figure}[h]
	\centering

	\subfloat[Cora\label{fig:trajectory_cora_con}]{
		\includegraphics[scale=0.35]{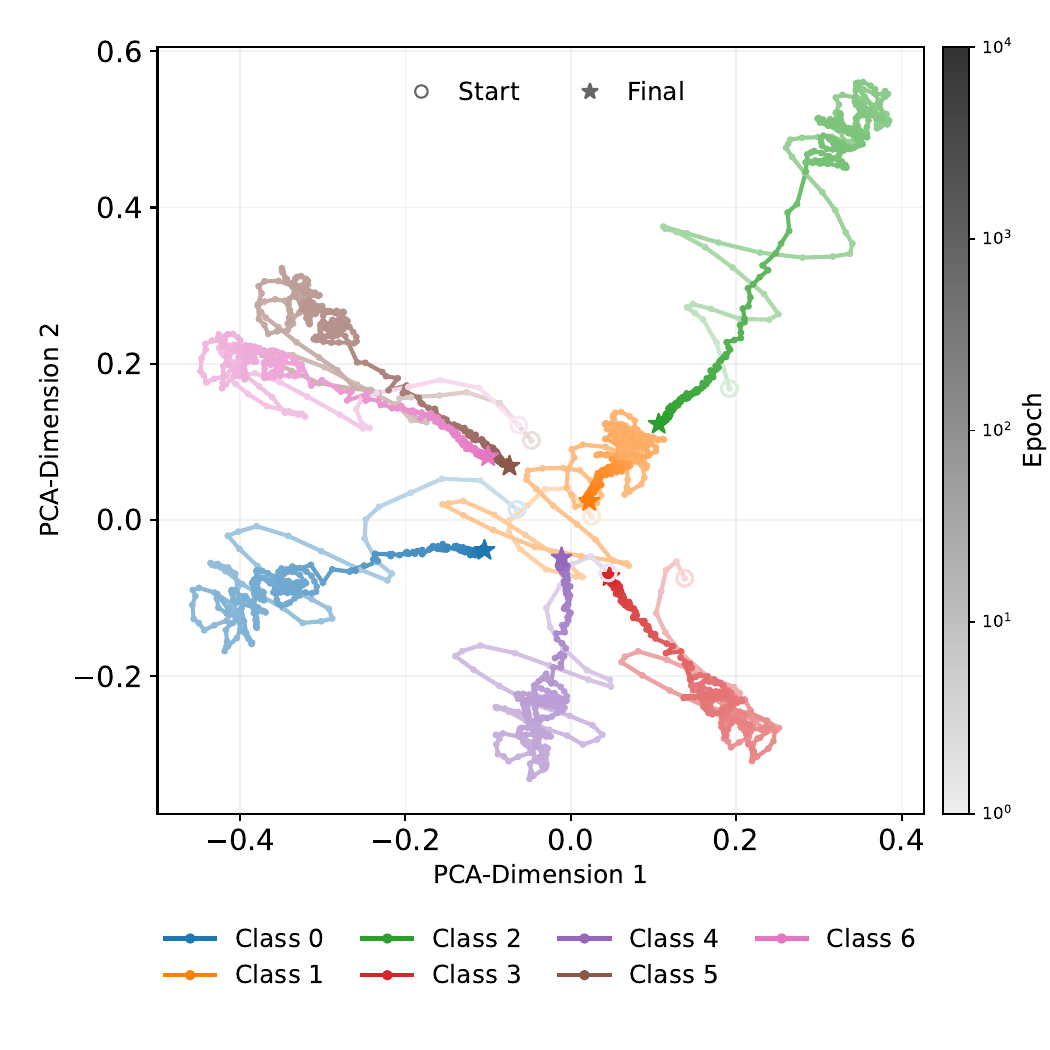}
	}
	\subfloat[CiteSeer\label{fig:trajectory_citeseer_con}]{
		\includegraphics[scale=0.35]{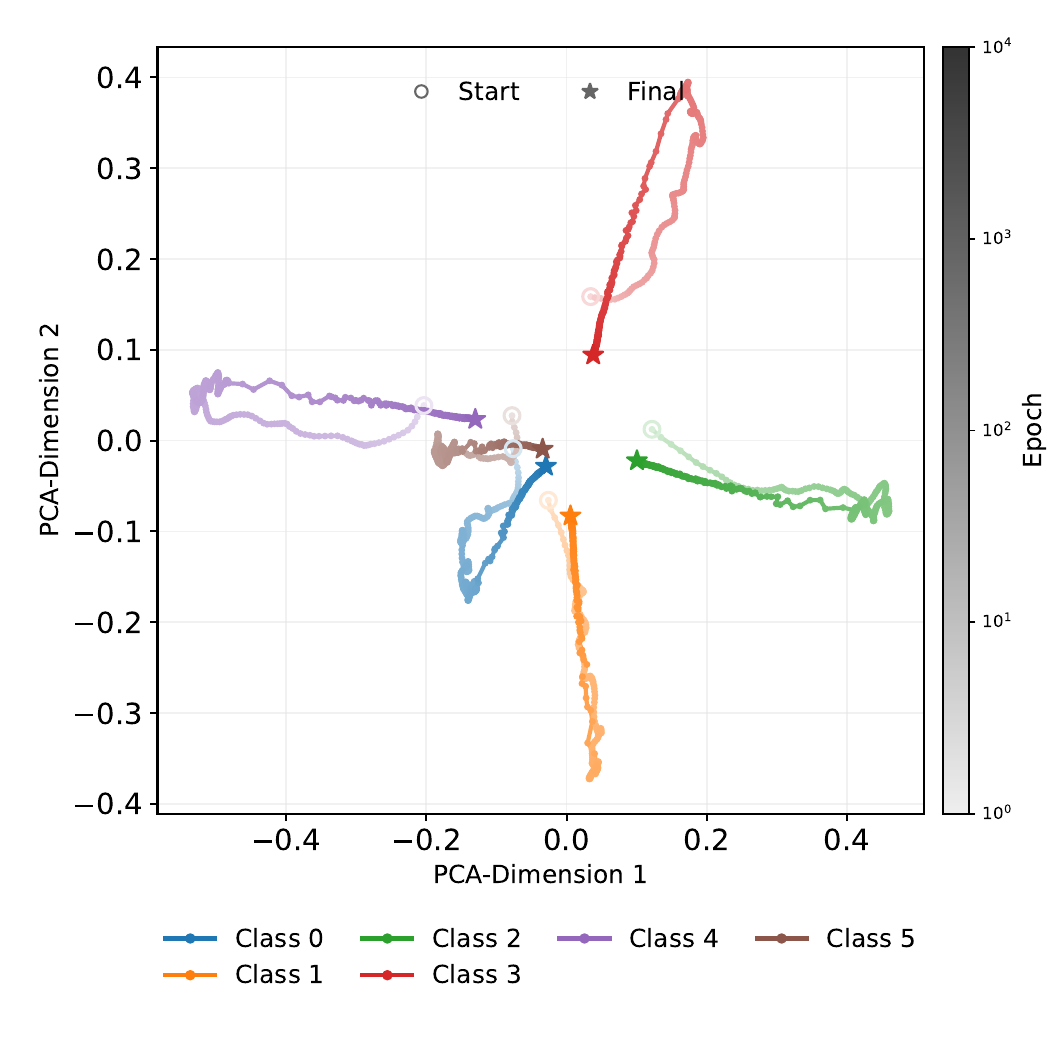}
	}

	\caption{Representation trajectories. Node embeddings are projected into two dimensions using PCA. Each colored trajectory traces the movement of the centroid of one class throughout training.}
	\label{fig:trajectory}

\end{figure}

\textbf{Representation drift trajectories.}
{We further visualize the representation trajectories throughout contrastive optimization on Cora and CiteSeer in \cref{fig:trajectory}. During the early high-return regime, representations from different classes rapidly evolve toward distinct class-specific regions, indicating that contrastive optimization initially helps form a more discriminative embedding structure. As training proceeds into the low-return regime, however, continued representation drift gradually moves the embeddings away from these well-separated configurations, and the final representations become less class-separable than those reached at intermediate stages. This pattern is consistently observed on both datasets, providing an intuitive illustration of contrastive overfitting: prolonged optimization continues to reshape the representation space even after useful class structure has emerged, eventually weakening the previously formed discriminative structure and degrading downstream representation quality.\fulljustify}

\begin{figure}[h]

	\centering
	\subfloat[sbm-community\label{fig:sbm-com}]{
		\includegraphics[scale=0.33]{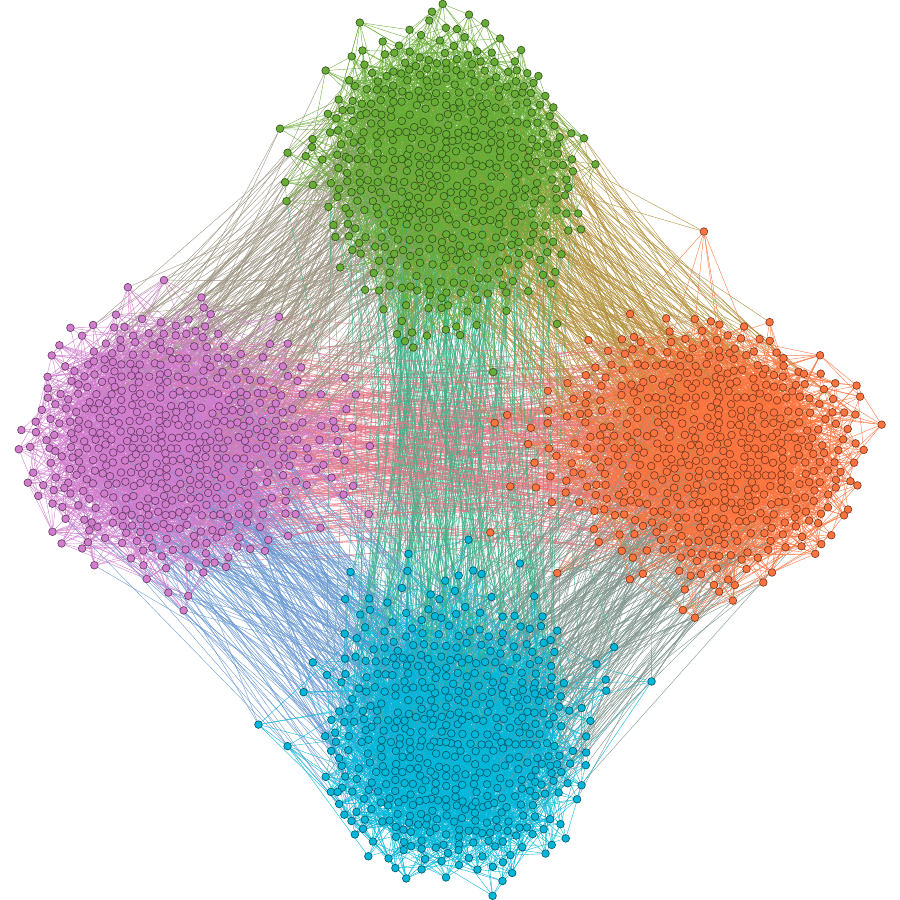}
	}
	\quad\quad
	\subfloat[sbm-feature\label{fig:sbm-fea}]{
		\includegraphics[scale=0.33]{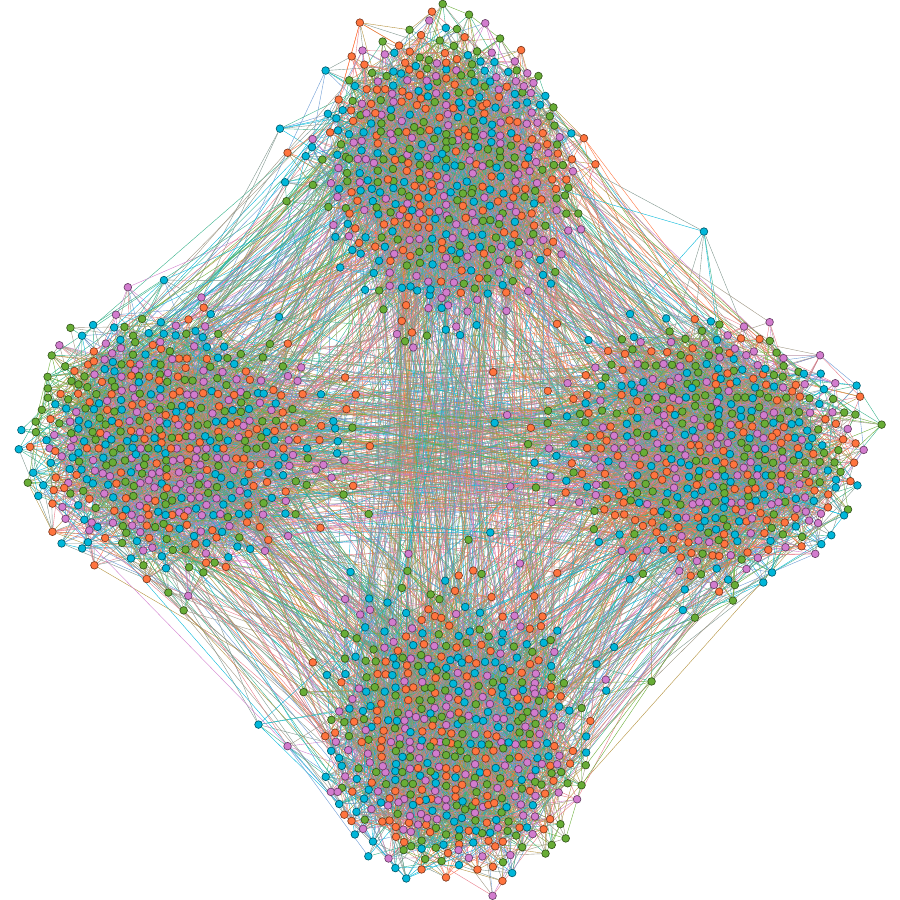}
	}
	\caption{Topology visualization of synthetic SBM graphs. Colors denote node classes.}
	\label{fig:vis_sbm}

\end{figure}

\textbf{Synthetic dataset.} As shown in \cref{fig:vis_sbm}, we visualize the graph topology of the SBM dataset.
For the SBM graph, we randomly partition the nodes into four communities. The probability of an edge between nodes within the same community is set to 0.021, which is 20 times higher than the inter-community edge probability of 0.001. For each node, we generate a 64-dimensional feature vector from one of four Gaussian distributions with different means and a shared standard deviation of 1. For the \textbf{sbm-feature} task, the label of each node is determined by the Gaussian distribution from which its feature vector is sampled, whereas for the \textbf{sbm-community} task, the label is determined by its community membership. We randomly split the nodes into 10\% for training, 10\% for validation, and the remaining 80\% for testing.

\newpage
\section{Theoretical Analysis}\label{app-sec:proof}
We first prove the three main-text theorems. \cref{app:structural-alignment} then connects the geometry in \cref{thm:simplex} and the drift bound in \cref{thm:pare_drift} to quantify structural degradation under continued optimization and structural preservation by {\method}.

\subsection{Proof of \cref{thm:simplex} }\label{app-proof-1}
\begin{tcolorbox}[theorybox]
	\thma*
\end{tcolorbox}

\begin{proof}
	Let $n:=2N$, $U:=[(Z^1)^\top,(Z^2)^\top]^\top$,
	$G:=UU^\top$, and let $p(a)$ index the positive partner of $u_a$.
	Write
	\[
		F(G):=\frac1n\sum_{a=1}^n
		\left[\log\sum_{b\ne a}e^{G_{ab}/\tau}
		-\frac{G_{a,p(a)}}\tau\right]
		=\mathcal L_{\mathrm{con}},
	\]
	\[
		\ell_*:=\log\!\left[1+(n-2)e^{-N/((N-1)\tau)}\right],
		\qquad c_\tau:=e^{-2/\tau}\min\{\tau^{-1},(2\tau^2)^{-1}\},
	\]
	\[
		S_*:=\frac{NI_N-\mathbf1_N\mathbf1_N^\top}{N-1},
		\qquad G_*:=\begin{pmatrix}S_*&S_*\\S_*&S_*\end{pmatrix},
		\qquad H:=G-G_*,\qquad v:=U^\top\mathbf1_n.
	\]
	Then $F(G_*)=\ell_*$, $G_*\mathbf1_n=0$, $H_{aa}=0$, and
	$H\mathbf1_n=Uv$.

	For $f(x):=\log\sum_{j=1}^{n-1}e^{x_j/\tau}$,
	$x\in[-1,1]^{n-1}$, and $h\in\mathbb R^{n-1}$, let
	\[
		w_j:=\frac{e^{x_j/\tau}}{\sum_k e^{x_k/\tau}}
		\geq\frac{e^{-2/\tau}}{n-1},
		\qquad \bar h:=\frac1{n-1}\sum_jh_j.
	\]
	Then
	\[
		h^\top\nabla^2 f(x)h
		=\frac1{\tau^2}\min_{t\in\mathbb R}\sum_jw_j(h_j-t)^2
		\geq\frac{e^{-2/\tau}}{\tau^2(n-1)}
		\sum_j(h_j-\bar h)^2.
	\]
	Taylor's formula, applied rowwise along $G_*+tH$, gives
	\begin{align*}
		F(G)-\ell_*
		  & \geq DF(G_*)[H]
		+\frac{e^{-2/\tau}}{2\tau^2n(n-1)}R,                 \\
		R & :=\sum_a\sum_{b\ne a}
		\left(H_{ab}-\frac1{n-1}\sum_{c\ne a}H_{ac}\right)^2 \\
		  & =\|H\|_F^2-\frac{\|Uv\|_2^2}{n-1}\geq0.
	\end{align*}

	Since $G_{a,p(a)}\leq1$ and
	$\sum_a\sum_{b\ne a}H_{ab}=\|v\|_2^2$,
	\begin{align*}
		DF(G_*)[H]
		 & =\frac{\|v\|_2^2+(n-1)\sum_a(1-G_{a,p(a)})}
		{n\tau\bigl(e^{N/((N-1)\tau)}+n-2\bigr)}       \\
		 & \geq\frac{e^{-2/\tau}}{n\tau(n-1)}\|v\|_2^2
		\geq\frac{c_\tau}{n(n-1)}\|v\|_2^2.
	\end{align*}
	Using
	\[
		\frac{e^{-2/\tau}}{2\tau^2n(n-1)}\geq\frac{c_\tau}{n^2},
		\qquad
		\|Uv\|_2^2=\sum_a(u_a^\top v)^2\leq n\|v\|_2^2,
	\]
	we obtain
	\begin{align*}
		F(G)-\ell_*
		 & \geq\frac{c_\tau}{n(n-1)}\|v\|_2^2
		+\frac{c_\tau}{n^2}
		\left(\|H\|_F^2-\frac{\|Uv\|_2^2}{n-1}\right) \\
		 & \geq\frac{c_\tau}{n^2}\|G-G_*\|_F^2.
	\end{align*}

	Since $G\succeq0$, $\operatorname{tr}G=n$, and
	$\operatorname{rank}G\leq d$,
	\[
		\|G\|_F^2\geq\frac{(\operatorname{tr}G)^2}{d}=\frac{n^2}{d}.
	\]
	Moreover,
	\[
		\|G_*\|_F^2=\frac{n^2}{N-1},\qquad
		0\preceq G_*\preceq\frac{n}{N-1}I_n,
		\qquad
		\operatorname{tr}(GG_*)\leq\frac{n}{N-1}\operatorname{tr}G
		=\frac{n^2}{N-1}.
	\]
	Therefore,
	\begin{align*}
		\|G-G_*\|_F^2
		 & =\|G\|_F^2+\|G_*\|_F^2-2\operatorname{tr}(GG_*) \\
		 & \geq n^2\left(\frac1d-\frac1{N-1}\right),
	\end{align*}
	Consequently,
	\[
		\mathcal L_{\mathrm{con}}
		\geq\ell_*+c_\tau\left[\frac1d-\frac1{N-1}\right]_+.
	\]
	Finally, $c_\tau>0$ gives
	\[
		F(G)=\ell_*\iff G=G_*
		\iff
		\begin{cases}
			z_i^1=z_i^2=z_i,       & 1\leq i\leq N, \\
			z_i^\top z_j=-1/(N-1), & i\ne j.
		\end{cases}
	\]
	Since $G_*\succeq0$, $\operatorname{diag}(G_*)=\mathbf1_n$,
	and $\operatorname{rank}G_*=N-1$, this configuration is realizable
	if and only if $d\geq N-1$.

\end{proof}

\subsection{Proof of \cref{thm:structure_dependence}}\label{app-proof-2}
\begin{tcolorbox}[theorybox]
	\thmb*
\end{tcolorbox}

\begin{proof}
	Let $P(\cdot \vert  W)$ denote the true conditional distribution
	of $Y$.
	For every candidate predictor $p(\cdot \vert  W)$,
	\[
		\mathbb{E}[-\log p(Y \vert  W)]
		=
		H(Y \vert  W)
		+
		\mathbb{E}_W \left[
			D_{\mathrm{KL}} \left(
			P(\cdot \vert  W)\,\|\,p(\cdot \vert  W)
			\right)
			\right].
	\]
	The KL term is nonnegative and vanishes for $p=P$, so
	$\mathcal{R}_{\mathrm{log}}^*(W)=H(Y \vert  W)$.

	By $Y\perp Z \vert (S,U)$ and the chain rule for mutual information,
	\begin{align*}
		I(Y;Z \vert  U)
		 & \leq I(Y,S;Z \vert  U)             \\
		 & =I(S;Z \vert  U)+I(Y;Z \vert  S,U) \\
		 & =I(S;Z \vert  U)\leq\epsilon.
	\end{align*}
	Since conditioning cannot increase the entropy of the
	discrete label,
	\begin{align*}
		\mathcal{R}_{\mathrm{log}}^*(Z)
		-\mathcal{R}_{\mathrm{log}}^*(S,U)
		 & =H(Y \vert  Z)-H(Y \vert  S,U)                 \\
		 & \geq H(Y \vert  Z,U)-H(Y \vert  S,U)           \\
		 & =H(Y \vert  U)-I(Y;Z \vert  U)-H(Y \vert  S,U) \\
		 & =\Delta_{\mathrm{str}}-I(Y;Z \vert  U)         \\
		 & \geq\Delta_{\mathrm{str}}-\epsilon.
	\end{align*}
\end{proof}

\subsection{Proof of \cref{thm:pare_drift}}\label{app-proof-3}
\begin{tcolorbox}[theorybox]
\thmc*
\end{tcolorbox}

\begin{proof}
	Let $F_t = \mathcal L_{\mathrm{con}}(\theta_{t})$. Since $0\le w_t\le1$ and $\eta\beta\le1$, smoothness gives
	\[
		F_t-F_{t+1}
		\ge
		\eta w_t\left(1-\frac{\beta\eta w_t}{2}\right)
		\|\nabla F(\theta_t)\|_2^2
		\ge
		\frac{\eta w_t}{2}\|\nabla F(\theta_t)\|_2^2
		\ge0.
	\]
	Thus $B_{t+1}=F_t-F_{t+1}$.
	Using Lipschitz continuity and $w_t \le \min (\bar B_t, 1) \le \bar B_t$,
	\begin{align*}
		C_{t+1}^2
		 & \le K^2\eta^2w_t^2\|\nabla F(\theta_t)\|_2^2 \\
		 & \le 2K^2\eta w_tB_{t+1}                      \\
		 & \le 2K^2\eta \bar B_tB_{t+1}.
	\end{align*}
	The arithmetic--geometric mean inequality yields
	\[
		C_{t+1}
		\le
		\frac{K \sqrt{2 \eta}}{2}
		\left(\bar B_t+B_{t+1}\right).
	\]
	For any $T>s$, the EMA recursion implies
	\begin{align*}
		\sum_{t=s}^{T-1}\bar B_t
		 & =
		\frac{\bar B_s-\mu\bar B_{T-1}}{1-\mu}
		+\sum_{t=s+1}^{T-1}B_t \\
		 & \le
		\frac{\bar B_s}{1-\mu}+F_s-F_T.
	\end{align*}
	Together with $\sum_{t=s}^{T-1}B_{t+1}=F_s-F_T$, this gives
	\begin{align*}
		\sum_{t=s+1}^{T}C_t
		 & \le
		K\sqrt{2\eta }
		\left(
		F_s-F_T+\frac{\bar B_s}{2(1-\mu)}
		\right) \\
		 & \le
		K\sqrt{2\eta }
		\left(
		F_s-F_{\mathrm{low}}
		+\frac{\bar B_s}{2(1-\mu)}
		\right).
	\end{align*}
	Letting $T\to\infty$ completes the proof.
\end{proof}

\subsection{Proof of \cref{cor:app-degeneration,cor:app-preservation}}
\label{app:structural-alignment}

We establish the properties of the structural alignment score in
\cref{def:structure_alignment}, prove
\cref{cor:app-degeneration,cor:app-preservation},
and discuss their implications and scope.

\textbf{Properties of structural alignment.}
Throughout this subsection, representations have unit-norm rows,
and $M$ satisfies the conditions in
\cref{def:structure_alignment}.
For a simple undirected graph containing both edges and non-edges,
one admissible choice is
\[
	M:=
	\frac{A-\bar a(\mathbf1\mathbf1^\top-I_N)}
	{\|A-\bar a(\mathbf1\mathbf1^\top-I_N)\|_F},
	\qquad
	\bar a:=\frac{\sum_{i\ne j}A_{ij}}{N(N-1)}.
\]
With this choice, $Q_M$ measures the magnitude of the association
between adjacency and pairwise cosine similarity after removing
the graph-density baseline. The score is used only for analysis,
and its task relevance depends on the structural relation
specified by $M$.

Three properties connect this score to the main-text theorems.
First, $0\le Q_M(Z)\le1$, since $\|M\|_F=1$ and
$\|ZZ^\top\|_F\le\|Z\|_F^2=N$.
Second, the score is invariant to orthogonal changes of coordinates
and vanishes at the regular-simplex Gram matrix
\[
	S_*:=\frac{NI_N-\mathbf1\mathbf1^\top}{N-1},
\]
because
\[
	\langle M,S_*\rangle_F
	=
	\frac{N\operatorname{tr}(M)-\sum_{i,j}M_{ij}}{N-1}
	=0.
\]
Third, for any normalized representations $Z,Z'$,
\begin{equation}
	\begin{aligned}
		|Q_M(Z)-Q_M(Z')|
		 & \le \frac{\|ZZ^\top-Z'Z'^\top\|_F}{N} \\
		 & \le 2\frac{\|Z-Z'\|_F}{\sqrt N}.
	\end{aligned}
	\label{eq:app-score-lipschitz}
\end{equation}
The first inequality follows from the reverse triangle inequality
and Cauchy--Schwarz. For the second, write
\[
	ZZ^\top-Z'Z'^\top
	=(Z-Z')Z^\top+Z'(Z-Z')^\top
\]
and use $\|Z\|_2,\|Z'\|_2\le\sqrt N$.

\begin{proof}[Proof of \cref{cor:app-degeneration}]
	Let
	\[
		U_t:=\begin{bmatrix}Z_t^1\\Z_t^2\end{bmatrix},
		\qquad
		G_t:=U_tU_t^\top,
		\qquad
		G_*:=\begin{pmatrix}S_*&S_*\\S_*&S_*\end{pmatrix}.
	\]
	The proof of \cref{thm:simplex} establishes
	\[
		\Delta_t
		\ge \frac{c_\tau}{4N^2}\|G_t-G_*\|_F^2,
	\]
	where $\Delta_t$ and $c_\tau$ are defined in
	\cref{cor:app-degeneration}.
	Since $\langle M,S_*\rangle_F=0$ and $\|M\|_F=1$,
	\[
		\begin{aligned}
			Q_M(Z_t^1)
			 & =\frac{|\langle M,Z_t^1(Z_t^1)^\top-S_*\rangle_F|}{N} \\
			 & \le\frac{\|Z_t^1(Z_t^1)^\top-S_*\|_F}{N}              \\
			 & \le\frac{\|G_t-G_*\|_F}{N}                            \\
			 & \le2\sqrt{\frac{\Delta_t}{c_\tau}}.
		\end{aligned}
	\]
	Applying \cref{eq:app-score-lipschitz} to $Z_t$ and $Z_t^1$
	therefore gives
	\[
		Q_M(Z_t)
		\le Q_M(Z_t^1)+2\frac{\|Z_t-Z_t^1\|_F}{\sqrt N}
		\le2\sqrt{\frac{\Delta_t}{c_\tau}}+2r_t.
	\]
\end{proof}

\textbf{When the bound implies structural degradation.}
The upper bound in \cref{cor:app-degeneration} does not require
$Q_M(Z_t)$ to decrease monotonically.
It certifies a decrease relative to an intermediate iterate $s$
whenever $t>s$ and $a_t<Q_M(Z_s)$.
In particular, if $d\ge N-1$, $\Delta_t\to0$, and $r_t\to0$,
then $Q_M(Z_t)\to0$.
Thus, any positive structural alignment acquired at an earlier
iterate must eventually decrease under these conditions.

More generally, if $Q_M(Z_s)>Q_M(Z_0)$ and
$\limsup_{t\to\infty}a_t<Q_M(Z_s)$, the maximum structural alignment
along the trajectory is attained at a finite, noninitial iterate.
This does not require a unique peak.
When $d<N-1$, however, \cref{thm:simplex} gives
$\Delta_t\ge C_{N,d,\tau}>0$, precluding $\Delta_t\to0$.
The finite-iteration bound remains valid, but it may be too loose
to certify degradation.

\begin{proof}[Proof of \cref{cor:app-preservation}]
	The set $\mathcal Z_Q^*$ is nonempty because $Q_M$ is continuous
	and $\mathcal K$ is nonempty and compact.
	For every admissible $s\ge1$ and every $t\ge s$,
	\cref{thm:pare_drift} gives
	\[
		\frac{\|Z_t-Z_s\|_F}{\sqrt N}
		\le\sum_{k=s+1}^{t}C_k
		\le\mathcal D_s.
	\]
	Together with \cref{eq:app-score-lipschitz}, this yields
	\[
		Q_M(Z_t)
		\ge Q_M(Z_s)-2\frac{\|Z_t-Z_s\|_F}{\sqrt N}
		\ge Q_M(Z_s)-2\mathcal D_s.
	\]
	For any $Z^*\in\mathcal Z_Q^*$, the triangle inequality gives
	\[
		\frac{\|Z_t-Z^*\|_F}{\sqrt N}
		\le
		\frac{\|Z_t-Z_s\|_F}{\sqrt N}
		+
		\frac{\|Z_s-Z^*\|_F}{\sqrt N}.
	\]
	Taking the infimum over $Z^*\in\mathcal Z_Q^*$ therefore gives
	\[
		\rho_Q(Z_t)
		\le\mathcal D_s+\rho_Q(Z_s),
	\]
	completing the proof.
\end{proof}

\section{Experimental Details}\label{app-sec:exp_detail}
%All baseline models
%
\subsection{Baselines}\label{app-sec:baselines}

In this section, we provide brief descriptions of the comparison methods and InfoNCE-based GCL variants used in our experiments.
We first introduce three unsupervised representation selection methods and one GCL regularization method used for comparison.

\begin{itemize}

	\item \textbf{$\alpha$-ReQ} \citep{agrawal2022alpha} evaluates representation quality from the eigenspectrum of the empirical feature covariance matrix. It fits the eigenspectrum with a power-law distribution and uses its decay coefficient $\alpha$ as a label-free indicator of downstream representation quality. Code link: \url{https://github.com/BARL-SSL/reptrix}

	\item \textbf{RankMe} \citep{garrido2023a} measures representation quality using the effective rank of the learned representation matrix, computed from the entropy of its normalized singular-value distribution. It provides a simple label-free criterion for model and hyperparameter selection. Code link: \url{https://github.com/BARL-SSL/reptrix}

	\item \textbf{LiDAR} \citep{thilak2024lidar} improves rank-based representation evaluation by distinguishing informative from uninformative representation directions. It constructs a surrogate self-supervised task and evaluates the effective rank of the corresponding Linear Discriminant Analysis (LDA) structure as an indicator of representation quality. Code link: \url{https://github.com/BARL-SSL/reptrix}

	\item \textbf{Contrast-Reg} \citep{kaili2023calibrating} studies the discrepancy between contrastive optimization and downstream performance, where reducing the losses of certain contrastive pairs may adversely affect downstream tasks. It introduces a plug-in regularizer to calibrate contrastive learning and improve the consistency between contrastive loss reduction and downstream representation quality. Code link: \url{https://github.com/MaKaili/Contrast-Reg}

\end{itemize}

We further consider twelve representative node-level GCL methods based on the InfoNCE objective.

\begin{itemize}

	\item \textbf{GRACE} \citep{zhu2020deep} constructs two stochastic graph views through edge dropping and feature masking and learns node representations by maximizing the agreement of the same node across views while separating different nodes with an InfoNCE-based objective. Code link: \url{https://github.com/CRIPAC-DIG/GRACE}

	\item \textbf{GCA} \citep{zhu2021Graph} extends GRACE with adaptive graph augmentations that preserve important graph structures and attributes. It assigns perturbation probabilities to edges and feature dimensions according to topology- and feature-based importance scores. Code link: \url{https://github.com/CRIPAC-DIG/GCA}

	\item \textbf{PiGCL} \citep{he2024new} identifies implicit conflicts between GNN message passing and InfoNCE-based instance discrimination. It dynamically detects conflicting contrastive signals from representation gradients and excludes them from the contrastive objective during training. Code link: \url{https://github.com/hedongxiao-tju/PiGCL}

	\item \textbf{ReGCL} \citep{ji2024regcl} analyzes the conflict between GNN message passing and contrastive learning from a gradient perspective. It mitigates this conflict through gradient-guided structure learning and a gradient-weighted InfoNCE objective. Code link: \url{https://github.com/RingBDStack/ReGCL}

	\item \textbf{ProGCL} \citep{xia2022progcl} addresses false negatives in hard-negative mining by estimating the probability that each negative sample is a true negative. It models the similarity distribution of negative pairs with a Beta Mixture Model and incorporates the estimated probabilities into hard-negative weighting or mixing. Code link: \url{https://github.com/junxia97/ProGCL}

	\item \textbf{GRACE+} \citep{chi2024enhancing} improves positive and negative pair construction by modeling anchor-aware sampling distributions according to node similarity, thereby increasing the likelihood of informative positive samples while reducing the influence of false negatives. Code link: \url{https://github.com/frankhlchi/SimEnhancedGCL}

	\item \textbf{HomoGCL} \citep{li2023homogcl} explicitly exploits graph homophily to expand the positive set beyond augmented views of the anchor node. It incorporates neighboring nodes as additional positives and assigns neighbor-specific significance weights to their contributions. Code link: \url{https://github.com/wenzhilics/HomoGCL}

	\item \textbf{GRAPE} \citep{hao2024towards} performs expansive and adaptive hard-negative mining based on the subspace-preserving principle. It identifies hard negatives beyond local message-passing neighborhoods and adaptively adjusts the hard-negative set during training. Code link: \url{https://github.com/zz-haooo/WWW24-GRAPE}

	\item \textbf{GRACE-IS} \citep{liu2024perfect} is motivated by the observation that perfect positive-pair alignment can reduce the contrastive loss while impairing downstream generalization. It combines information- and spectrum-based augmentation strategies to avoid excessive alignment and improve the quality of the learned representations. Code link: \url{https://github.com/somebodyhh1/GRACEIS}

	\item \textbf{E2Neg} \citep{huang2025does} addresses the redundancy of negative samples in GCL by selecting a small set of representative and topologically decoupled negatives. It combines spectral clustering, centrality-based node selection, and subgraph reconstruction to improve negative sampling efficiency while preserving representation discriminability. Code link: \url{https://github.com/hedongxiao-tju/E2Neg}

	\item \textbf{SPGCL} \citep{shan2026revisiting} investigates how GNN message passing weakens the learning signals from positive samples. It selectively propagates features with high Dirichlet energy while leveraging low-energy features to estimate positive sampling probabilities. Code link: \url{https://github.com/hedongxiao-tju/SPGCL}

	\item \textbf{CaliGCL} \citep{lin2025caligcl} addresses similarity estimation bias and semantic shift bias in GCL. It introduces an exponential partitioned similarity measure to emphasize aligned feature components and a semantic consistency discriminator to calibrate contrastive supervision under graph augmentations. Code link: \url{https://gengyulyu.github.io/homepage/assets/codes/CaliGCL.zip}

\end{itemize}

\subsection{Datasets}
\label{app-sec:datasets}
In this section, we give brief introductions of the datasets used  in this paper. \cref{tab:dataset} shows detailed information of each dataset.
\begin{table}[htbp]
	\centering
	\caption{Dataset statistics.}
	\resizebox{.6\linewidth}{!}{
	\begin{tabular}{lcccc}
		\toprule
		Dataset &  \#Nodes  &   \#Edges    &  \#Attributes  &  \#Classes  \\
		\midrule
		Cora  & 2,708 & 10,556 & 1,433 & 7 \\
		CiteSeer & 3,327 & 9,228 & 3,703 & 6 \\
		PubMed & 19,717 & 88,651 & 500   & 3 \\
		Am-Photo & 7,650 & 238,163 & 745 & 8 \\
		Am-Computer & 13,752 & 491,722 & 767 & 10 \\
		Wiki-CS & 11,701 & 431,726 & 300 & 10 \\
		\bottomrule
	\end{tabular}%
}
	\label{tab:dataset}%
\end{table}%

\begin{itemize}
	\item \textbf{Cora} \citep{yang2016revisiting}: A citation network where each node represents a scientific publication in the field of machine learning, and edges denote citation relationships between papers. Each publication is described by a sparse bag-of-words feature vector derived from its abstract, and is categorized into one of seven predefined research topics.
	\item \textbf{CiteSeer} \citep{yang2016revisiting}: A citation network composed of scientific publications in the field of computer science. Similar to Cora, nodes represent documents and edges represent citation links. Each document is represented by a sparse bag-of-words vector of its content.
	\item \textbf{PubMed} \citep{yang2016revisiting}: A citation network of biomedical research papers from the PubMed database. Each node corresponds to a paper, and edges indicate citation links. Node features are TF-IDF weighted word vectors based on the paper abstracts.
	\item \textbf{Am-Photo} \citep{shchur2018pitfalls}: A network of co-purchase relationships constructed from Amazon, where nodes represent products and edges indicate that two products are frequently bought together. Each node is associated with a sparse bag-of-words feature vector derived from product reviews and is labeled according to its category.
	\item \textbf{Am-Computer} \citep{shchur2018pitfalls}: A co-purchase network constructed from Amazon, where nodes represent products in the Computers category and edges indicate that two products are frequently purchased together. Each node is associated with a sparse bag-of-words feature vector derived from product reviews and is labeled according to its product category.
	\item \textbf{Wiki-CS} \citep{mernyei2020wiki}: A reference network derived from Wikipedia, where nodes represent computer science-related articles and edges denote hyperlinks between them. Each node is assigned one of ten class labels, corresponding to distinct subfields within computer science. Node features are computed by averaging the pre-trained GloVe word embeddings of the words appearing in the respective article.
\end{itemize}

\subsection{Evaluation Protocol}
\label{app:evaluation_protocol}

\textbf{Backbone configuration.}
For each backbone--dataset pair, we follow the original implementation and tune the backbone hyperparameters within the search spaces in \cref{tab:hyperparameters} to reproduce the reported performance, accounting for differences in hardware and software environments. We assess reproduction quality through labeled downstream evaluations of embeddings obtained throughout training. Once determined, the configuration is fixed and shared by the original backbone and its {\method} variant, including the encoder architecture, projection head, graph augmentations, contrastive objective, optimizer configuration, and backbone hyperparameters. {\method} requires no additional hyperparameter search: its exponential moving average coefficient $\mu=0.9$ and numerical stability constant $\epsilon=10^{-12}$ are fixed across all backbones and datasets.

In the main experiments, the original backbone and its {\method} and Contrast-Reg variants are trained for $T=10{,}000$ epochs. \textbf{Final}, \textbf{\method}, and \textbf{Contrast-Reg} report results obtained from their respective final checkpoints. {\method} computes its regulation weights exclusively from contrastive loss reduction and representation drift. Once the backbone configuration is fixed, neither node labels nor downstream evaluation scores are used to regulate encoder updates, determine the training duration, or select the checkpoint reported for any of these methods.

\textbf{Checkpoint selection.}
\textbf{$\alpha$-ReQ}, \textbf{RankMe}, and \textbf{LiDAR} operate on the same original backbone training trajectory, without modifying the backbone's training procedure. We compute their label-free scores at every epoch, and each method selects one checkpoint according to its respective selection criterion. The reported accuracy is obtained by evaluating that checkpoint using the frozen-encoder protocol below. Downstream labels and classification scores are not used for these selections.
For \textbf{Oracle}, we evaluate the frozen embeddings of the original backbone after each of the first 200 epochs due to the high sensitivity of downstream performance to the training horizon early in training, and every 50 epochs thereafter. We report the highest downstream classification test accuracy among these checkpoints. Oracle therefore uses label information to identify the best-performing epoch. It provides a retrospective reference for attainable backbone performance and reproduction quality, and is excluded from the ranking of unsupervised methods.

\textbf{Downstream evaluation and reporting.}
For every evaluated checkpoint, we freeze the encoder, extract node embeddings, and train a logistic regression classifier using the training labels. Validation labels are used for classifier selection, and test labels are used to measure classification accuracy. Classifier training does not update the encoder; downstream validation selects the classifier operating on fixed embeddings, without changing the encoder checkpoint.

{We follow the standard public splits for Cora, CiteSeer, and PubMed (20 training nodes per class, 500 validation nodes, and 1,000 test nodes), and random 10\%/10\%/80\% splits for Am-Photo, Am-Computer, and Wiki-CS following \citet{zhu2021Graph}. All compared methods use the same downstream evaluation protocol. We report the mean accuracy and standard deviation over 10 random seeds.\fulljustify}

\subsection{Discussion of \method}
\label{app:pare_discussion}

\textbf{Progress-adaptive regulation.}
{\method} can be interpreted as a progress-adaptive regulation of the effective learning rate, where the base learning rate $\eta$ is dynamically modulated by the regulation weight $w_t$ in \cref{eq:adaptive_update}. The key distinction from conventional learning-rate schedules lies in how the update strength is determined. Predetermined schedules adjust the learning rate as a predefined function of training time, whereas {\method} determines $w_t$ from the observed optimization progress, jointly considering the recent contrastive gain and the representation movement required to achieve it. Therefore, {\method} does not aim to replace the optimizer or modify the contrastive objective, but instead provides a plug-in mechanism for adapting the effective update strength according to the evolving training dynamics. \cref{fig:robustness,fig:robustness_schedules} further shows that such progress-adaptive regulation is more robust than predetermined decay under contrastive overfitting.

\textbf{Loss convention and hyperparameter setting.}
The progress statistics used by {\method} are computed from the normalized mean contrastive objective used consistently throughout this work. For different GCL backbones, their original losses are converted to the same mean-reduced convention before computing the contrastive gain and marginal return. Accordingly, the scale of the progress statistics is defined with respect to this common loss convention. Moreover, ``no additional hyperparameter tuning'' refers specifically to the parameters introduced by {\method}: the backbone configuration is first determined following its original implementation and is then kept fixed for both the original backbone and its {\method} variant. The EMA coefficient $\mu=0.9$ and numerical stability constant $\epsilon=10^{-12}$ are fixed across all backbones and datasets. Thus, {\method} does not use downstream labels or validation performance to regulate encoder updates, determine the training duration, or select the reported checkpoint.

\cref{thm:pare_drift} provides a trajectory-level characterization of the regulation principle under standard smoothness and Lipschitz assumptions. Its purpose is to isolate how progress-adaptive suppression can bound additional representation movement once optimization enters a low-gain and low-return regime. Practical GCL training may additionally involve stochastic graph augmentations and different optimizer implementations; we therefore view the theorem as a theoretical characterization of the regulation mechanism rather than an exact description of every practical optimization trajectory. The empirical results across different GCL backbones, training horizons, and base learning rates complement this analysis and demonstrate the robustness of {\method} under practical training settings.

\section{Implementation Details}
\subsection{Implementation of {\method}}

As shown in \cref{alg:code}, we provide a PyTorch-style pseudocode of {\method}.
Each backbone and its {\method} variant share the same architecture, augmentations, objective, and optimizer configuration. At each training iteration, {\method} computes the regulation weight $w_t$ from the observed contrastive gain and representation drift, and uses it to scale the encoder update. In stochastic GCL training, consecutive loss differences may contain augmentation-induced fluctuations; EMA smoothing is used to estimate their local trend. Therefore, integrating {\method} does not require modifying the underlying contrastive objective or model architecture. We keep all hyperparameters the same between a GCL backbone and its variant equipped with {\method}. The hyperparameters $\mu$ and $\epsilon$ are fixed across all methods and datasets.
	{\method} operates on the normalized mean contrastive objective defined in \cref{eq:infonce1}; all backbone losses are converted to the same mean-reduced convention before computing the progress statistics.

\begin{algorithm}[htbp]
	\caption{PyTorch-style pseudocode of {\method}.}
	\label{alg:code}
	\begin{lstlisting}[language=python]
# mu = 0.9, eps = 1e-12 (mu and eps are fixed for all methods and datasets)

B_ema, C_ema = 0, 0
L_prev, Z_prev = None, None

for t in range(T):
    # standard GCL forward
    Z = encoder(G)
    L = contrastive_loss(G)

    if t > 0:
        # estimate optimization gain and representation drift
        B = max(L_prev - L, 0)
        C = norm(Z - Z_prev) / sqrt(N)

        # exponential moving average
        B_ema = mu * B_ema + (1 - mu) * B
        C_ema = mu * C_ema + (1 - mu) * C

        # progress-adaptive regulation
        R = B_ema / (C_ema + eps)
        w = min(B_ema, 1) * min(R, 1)
    else:
        w = 1

    # regulated encoder update
    theta -= eta * w * grad(L, theta)

    L_prev, Z_prev = L, Z.detach()
\end{lstlisting}
\end{algorithm}

% Requires the manuscript's \method macro, booktabs, and cleveref.
\subsection{Complexity Analysis}
\label{sec:complexity_analysis}

\textbf{Full-graph monitoring.}
At each parameter update, {\method} encodes the original, unaugmented graph
without gradient tracking. Let $Z_t\in\mathbb{R}^{N\times d}$ contain the
resulting $d$-dimensional representations of all $N$ nodes at step $t$.
Given $Z_t$ and $Z_{t-1}$, computing the representation drift
$C_t=\|Z_t-Z_{t-1}\|_F/\sqrt{N}$ takes $\mathcal{O}(Nd)$ time.
Once the contrastive loss is available, computing the contrastive gain,
updating the exponential moving averages, and determining the regulation
weight take $\mathcal{O}(1)$ time in total.

Let $T_{\mathrm{fwd}}$ and $S_{\mathrm{fwd}}$ denote the time and working
memory of the monitoring forward pass. The additional time per update
and the increase in peak memory satisfy
\[
	\Delta T = T_{\mathrm{fwd}}+\mathcal{O}(Nd),
	\qquad
	\Delta S \leq S_{\mathrm{fwd}}+\mathcal{O}(Nd).
\]
Only $Z_{t-1}$ and a constant number of scalars persist between updates.
The current representations and any explicitly materialized difference
matrix also occupy $\mathcal{O}(Nd)$ space. If the backbone already
computes the same unaugmented representations at the same parameter
values, {\method} can reuse them, reducing the extra time to
$\mathcal{O}(Nd)$ per update.

\textbf{All-pairs contrastive learning with GRACE.}
Let $p$ denote the dimension of the projected embeddings used to compute
similarities. GRACE can compute all pairwise similarities at once or
process $b$ anchors at a time. In the latter case, each block compares
up to $b$ anchors with all $N$ nodes at a cost of $\mathcal{O}(bNp)$.
Processing all $N$ anchors still takes $\mathcal{O}(N^2p)$ time.
The block losses contribute to a single parameter update, so {\method}
computes full-graph drift only once per update.

\begin{table}[htbp]
	\centering
	\caption{Cost per parameter update for GRACE. The last row gives the
		additional cost of {\method} for either implementation.
		$T_{\mathrm{enc}}$ and $S_{\mathrm{enc}}$ denote the time and peak memory
		required to train the encoder and projection head.}
	\label{tab:pare_complexity}
	\small
	\medskip
	\setlength{\tabcolsep}{5pt}
	\renewcommand{\arraystretch}{1.1}
	\begin{tabular*}{\linewidth}{@{\extracolsep{\fill}}lll@{}}
		\toprule
		Computation & Time per update & Peak memory bound \\
		\midrule
		GRACE, full similarity matrices
		& $T_{\mathrm{enc}}+\mathcal{O}(N^2p)$
		& $S_{\mathrm{enc}}+\mathcal{O}(N^2)$ \\
		GRACE, memory-efficient blocks
		& $T_{\mathrm{enc}}+\mathcal{O}(N^2p)$
		& $S_{\mathrm{enc}}+\mathcal{O}(bN)$ \\
		\midrule
		Additional cost of {\method}
		& $T_{\mathrm{fwd}}+\mathcal{O}(Nd)$
		& $S_{\mathrm{fwd}}+\mathcal{O}(Nd)$ \\
		\bottomrule
	\end{tabular*}
\end{table}

The $\mathcal{O}(bN)$ bound in \cref{tab:pare_complexity} assumes that
only a constant number of similarity blocks are held in memory at a
time, including during backpropagation. Accumulating all block losses
for a single backward pass can retain intermediate tensors from every
block and still require $\mathcal{O}(N^2)$ space.

On graphs with $\mathcal{O}(N)$ edges, a sparse message-passing encoder
with fixed depth and layer widths takes $\mathcal{O}(N)$ time and space
per forward pass. For fixed $b$, $d$, and $p$, monitoring therefore adds
linear time to GRACE's quadratic computation. The extra memory is
linear in $N$, preserving the quadratic peak memory bound for full
similarity matrices and the linear bound for memory-efficient blocks.

\textbf{Subgraph mini-batch training.}
When each update uses a sampled subgraph, consecutive batches may
contain different nodes. In our large-scale experiments, we fix the
sequence of subgraphs across epochs, including their edges and node
ordering. For batch $k$, let $B_k$ be its center nodes and let
$Z_k^{(e)}\in\mathbb{R}^{|B_k|\times d}$ contain their representations
computed on the unaugmented subgraph in epoch $e$. We align rows by
node ID and compute
\[
	\delta_k^{(e)}
	= \frac{\|Z_k^{(e)}-Z_k^{(e-1)}\|_F}{\sqrt{|B_k|}},
	\qquad e\geq 2.
\]
The comparison spans one epoch and can therefore reflect multiple
parameter updates. Keeping each center node's neighborhood fixed
removes variation due to neighborhood resampling.

Let $T_{\mathrm{fwd},k}$ denote the time to encode the center nodes
and their required neighborhoods in subgraph $k$. If the center sets
partition the nodes, the extra computation per epoch takes
\[
	\sum_k \bigl(T_{\mathrm{fwd},k}+\mathcal{O}(|B_k|d)\bigr)
	= \sum_k T_{\mathrm{fwd},k}+\mathcal{O}(Nd).
\]
The drift calculation visits each center node once per epoch, although
overlapping neighborhoods may cause the encoder to process a node
multiple times.

\textbf{Representation cache.}
Storing one previous vector per node requires $4Nd$ bytes in FP32,
or $2.34$~GiB on ogbn-products with $N=2{,}449{,}029$ and $d=256$.
To limit GPU memory use, one can store the detached vectors in CPU
memory, load the previous vectors for $B_k$, and overwrite their cache
entries after computing $\delta_k^{(e)}$. This requires
$\mathcal{O}(|B_k|d)$ GPU space for the cached vectors in addition to
the forward pass and transfers $\mathcal{O}(Nd)$ values between CPU
and GPU per epoch.

\textbf{Measured overhead.}
\Cref{tab:pare_overhead} compares GRACE with and without {\method}
under matched hardware and software conditions. On the six full-batch
datasets, {\method} increases epoch time by 1.88--19.34\% and peak GPU
memory by 1.12--4.29\%. With fixed subgraph batches, {\method} increases
epoch time by 15.42\% and peak GPU memory by 24.82\% on ogbn-arxiv.
On ogbn-products, the largest graph evaluated, the corresponding
increases are 8.72~s per epoch (7.73\%) and 499.67~MiB (26.49\%).

\begin{table}[htbp]
	\centering
	\caption{Epoch time and peak GPU memory (excluding CPU storage).
		Each $\Delta$ gives the percentage increase over GRACE.
		With up to 1,024 center nodes per subgraph batch, each epoch comprises
		166 batches on ogbn-arxiv and 2,392 on ogbn-products.}
	\label{tab:pare_overhead}
	\small
	\medskip
	\setlength{\tabcolsep}{3pt}
	\renewcommand{\arraystretch}{1.1}
	\begin{tabular*}{\linewidth}{@{\extracolsep{\fill}}lrrrrrrr@{}}
		\toprule
		& & \multicolumn{3}{c}{Time per epoch} & \multicolumn{3}{c}{Peak GPU memory (MiB)} \\
		\cmidrule(lr){3-5}\cmidrule(l){6-8}
		Dataset & $N$ & GRACE & +{\method} & $\Delta$ (\%) & GRACE & +{\method} & $\Delta$ (\%) \\
		\midrule
		\multicolumn{8}{@{}l}{\textit{Full-batch training (time in ms)}} \\
		Cora         & 2,708  &  3.05 &  3.64 & 19.34 &    288.97 &    300.06 & 3.84 \\
		CiteSeer     & 3,327  &  4.26 &  5.02 & 17.86 &    516.75 &    538.89 & 4.29 \\
		Am-Photo     & 7,650  & 21.15 & 23.77 & 12.39 &  1,769.11 &  1,825.40 & 3.18 \\
		Wiki-CS      & 11,701 & 43.48 & 47.59 &  9.45 &  3,901.84 &  3,988.98 & 2.23 \\
		Am-Computers & 13,752 & 56.13 & 60.61 &  7.98 &  5,411.40 &  5,511.88 & 1.86 \\
		PubMed       & 19,717 & 84.82 & 86.41 &  1.88 & 10,765.61 & 10,886.00 & 1.12 \\
		\midrule
		\multicolumn{8}{@{}l}{\textit{Subgraph mini-batch training (time in s)}} \\
		ogbn-arxiv    &   169,343 &   1.00 &   1.15 & 15.42 &   239.45 &   298.88 & 24.82 \\
		ogbn-products & 2,449,029 & 112.85 & 121.57 &  7.73 & 1,886.34 & 2,386.01 & 26.49 \\
		\bottomrule
	\end{tabular*}
\end{table}

\subsection{Hyperparameters}

As shown in \cref{tab:hyperparameters}, due to differences in hardware and deep learning libraries, we tune the hyperparameters of each GCL method following the original papers to reproduce their reported performance. {\method} requires no additional hyperparameter tuning.

\begin{table}[htbp]
	\centering
	\caption{Hyperparameter setting.}
	\label{tab:hyperparameters}

	\begin{tabular}{lcccc}
		\toprule
		\textbf{Category} & \textbf{Hyperparameter}                                              & \textbf{Search space} \\
		\midrule

		\multirow{10}{*}{\makecell[c]{Shared                                                                             \\hyperparameters}}
		                  & learning rate
		                  & $\{10^{-4},\,5\times10^{-4},\,10^{-3}, \,5\times10^{-3},\,10^{-2}\}$                         \\

		                  & hidden dimension
		                  & $\{128,\,256,\,512,\,1024\}$                                                                        \\

		                  & projection dimension
		                  & $\{0,\,64,\,128,\,256,\,512\}$                                                               \\

		                  & number of GNN layers
		                  & $\{2\}$                                                                                      \\

		                  & weight-decay coefficient
		                  & $\{0, 10^{-5}\}$                                                                             \\

		                  & edge-drop rates $(p_{e,1},p_{e,2})$
		                  & $\{0,\,0.1,\,0.2,\,0.3,\,0.4,\,0.5\}$                                                        \\

		                  & feature-drop rates $(p_{f,1},p_{f,2})$
		                  & $\{0,\,0.1,\,0.2,\,0.3,\,0.4,\,0.5\}$                                                        \\

		                  & temperature $\tau$
		                  & $\{0.2,\,0.3,\,0.4,\,0.5,\,0.6,\,0.7,\,0.8,\,0.9,\,1.0,\,1.5\}$                              \\

		                  & training epochs
		                  & $10,000$                                                                                     \\

		\midrule

		\multirow{3}{*}{GRACE+}
		                  & positive threshold $\tau_{\mathrm{pos}}$
		                  & $\{0.1,\,1,\,10\}$                                                                           \\

		                  & negative threshold $\tau_{\mathrm{neg}}$
		                  & $\{10^{-3},\,0.1,\,10\}$                                                                     \\

		                  & feature weight $\lambda_f$
		                  & $\{0.5,\,0.6,\,0.7,\,0.9\}$                                                                  \\
		\midrule

		\multirow{2}{*}{HomoGCL}
		                  & number of clusters $K$
		                  & $\{5,\,10,\,30\}$                                                                            \\

		                  & homophily coefficient $\alpha$
		                  & $\{1.0\}$                                                                                    \\

		\midrule
		\multirow{2}{*}{PiGCL}
		                  & negative-sample ratio
		                  & $\{0.05,\,0.15,\,0.5\}$                                                                      \\

		                  & negative-matrix update interval
		                  & $\{5,\,10\}$                                                                                 \\
		\midrule

		\multirow{6}{*}{GRAPE}
		                  & update interval
		                  & $\{2,\,5,\,10\}$                                                                             \\

		                  & regularization coefficients $(\lambda,\mu)$
		                  & $\lambda\in\{1,\,100\}$, $\mu=0.5$                                                           \\

		                  & classifier learning rate and epochs
		                  & $\eta_C=0.1$, $T_C=10$                                                                       \\

		                  & propagation coefficient $\eta$
		                  & $\{1000\}$                                                                                   \\

		                  & threshold $\theta$
		                  & $\{1.0\}$                                                                                    \\

		                  & number of propagation hops $k$
		                  & $\{2,\,3,\,4,\,5\}$                                                                          \\

		\bottomrule
	\end{tabular}
\end{table}

All experiments are conducted on an NVIDIA RTX 5090 GPU.

\end{document}